\documentclass[final]{clv2025}
\jname{Preprint}
\jinfo{}
\dochead{}
\renewcommand{\footmark}{}
\usepackage{amsmath,booktabs,array,longtable,pdflscape,placeins,fix-cm,needspace}
\let\CLrmdefault\rmdefault
\let\CLsfdefault\sfdefault
\let\CLttdefault\ttdefault
\let\CLencodingdefault\encodingdefault
\usepackage[no-math]{fontspec}

\usepackage{tcolorbox}
\tcbuselibrary{breakable,listings,skins}
\newtcblisting{promptcode}[1]{
  enhanced,
  breakable,
  listing only,
  listing engine=listings,
  title={#1},
  title after break={#1 (continued)},
  colback=black!2,
  colframe=black!25,
  colbacktitle=black!7,
  coltitle=black,
  fonttitle=\sffamily\bfseries\small,
  boxrule=0.35pt,
  arc=1pt,
  left=6pt,
  right=6pt,
  top=5pt,
  bottom=5pt,
  before skip=8pt,
  after skip=10pt,
  listing options={
    basicstyle=\ttfamily\small,
    columns=fullflexible,
    keepspaces=true,
    breaklines=true,
    breakatwhitespace=true,
    showstringspaces=false,
    showspaces=false,
    tabsize=2,
    breakindent=0pt,
    breakautoindent=false,
    keepspaces=true,
    literate={→}{{$\rightarrow$}}1
  }
}

\AtBeginDocument{\SetSymbolFont{itgreek}{bold}{OML}{pns}{m}{n}}
\newfontfamily\ipafont{Charis-Regular.ttf}[BoldFont=Charis-Bold.ttf,ItalicFont=Charis-Italic.ttf]
\newfontfamily\hanfont{FandolSong-Regular.otf}
\newfontfamily\tamilfont{NotoSerifTamil-Regular.ttf}[Script=Tamil]
\let\rmdefault\CLrmdefault
\let\sfdefault\CLsfdefault
\let\ttdefault\CLttdefault
\let\encodingdefault\CLencodingdefault
\normalfont
\newcolumntype{P}[1]{>{\raggedright\arraybackslash}p{#1}}
\makeatletter
\long\def\LT@makecaption#1#2#3{%
\LT@mcol\LT@cols c{\hbox to\z@{\hss
\parbox[t]{\LTcapwidth}{\small\raggedright\textbf{#2}\par #3\strut}\hss}}}
\makeatother
\newcommand{\papertitle}{Cross-Lingual Equity in LLM Phonological Competence: G2P and IPA Comprehension}
\hypersetup{hidelinks,
  pdftitle={\papertitle},
  pdfauthor={Qi Li, Peida Miao, Tao Ji, Tao Gui, Qi Zhang, Xipeng Qiu, Xuanjing Huang}
}
\runningtitle{}
\runningauthor{}
\begin{document}
\title{\papertitle}
\author{%
  Qi Li\thanks{Equal contribution},
  Peida Miao$^{*}$,\\
  Tao Ji\thanks{Corresponding author},
  Tao Gui,
  Qi Zhang,
  Xipeng Qiu,
  Xuanjing Huang%
}

\affilblock{%
  \affil{Fudan University\\\quad
    \href{mailto:liqi_@fudan.edu.cn,pdmou24@m.fudan.edu.cn,taoji@fudan.edu.cn}{%
      \texttt{\{liqi\_@, pdmou24@m., taoji@\}fudan.edu.cn}}}%
}

\maketitle

\begin{abstract}How equitably do large language models (LLMs) produce and interpret phonological representations across languages? We evaluate nine LLMs on grapheme-to-phoneme conversion (G2P) in 108 languages. In 60 of these languages, six models also answer matched reading comprehension questions. Each item appears in standard orthography and in a version with the passage, question, and answer options transcribed in the International Phonetic Alphabet (IPA). The seven core models rank languages almost identically by phoneme error rate (Kendall's $W = 0.910$), with substantially higher error rates in low-resource languages. Language family accounts for the largest share of explained variation in G2P error. All six models answer fewer questions correctly in the IPA condition, with mean accuracy losses ranging from 2.2 to 32.0 percentage points. Across languages, these losses correlate strongly with mean G2P phoneme error rates (Spearman's $\rho = 0.764$). Verbalized confidence tracks how closely transcriptions match the reference. Yet among responses with reported confidence of at least 90\%, exact-match accuracy averages only 39.9\% across the seven core models. High-confidence responses are especially unreliable in low-resource languages. Five examples in the target language narrow the estimated absolute gap in phoneme error rates between low- and high-resource languages in all seven models. One model upgrade narrows this gap while widening the gap in whole-word errors. Evaluations of cross-lingual equity should report which languages benefit from model improvements and how conclusions vary across metrics.\end{abstract}

\FloatBarrier

\section{Introduction}
\label{sec:1}

LLMs have demonstrated strong performance across text-based natural language processing (NLP) tasks, including question answering, machine translation, and language understanding \citep{qin2026}. They have also entered everyday activities such as writing and information seeking \citep{chatterji2025}, and their use in language teaching and learning is being explored \citep{mompean2024}. By October 2026, more than 1.2 billion people were using ChatGPT every week \citep{openai2026}. Demand also extends to researchers and practitioners working on under-resourced languages. However, these capabilities are distributed unevenly across languages. A survey of this community documents the use of LLMs for resource construction, alongside concerns that available NLP tools underperform and fail to meet users' needs \citep{ousidhoum2025}. A comparison of ChatGPT's answers with those of native Hausa speakers likewise reveals gaps and biases in its knowledge of Hausa culture and emotions \citep{ahmad2024}. These concerns are reflected in standard NLP evaluations, where generative models struggle more with low-resource languages \citep{ahuja2023}. Factual question answering often yields lower accuracy outside English \citep{zhang2023}, while evaluations of locally grounded knowledge reveal substantial cross-lingual accuracy gaps \citep{hupkes2026}.

Beyond written meaning, general-purpose LLMs exhibit phonological capabilities and have been tested on G2P, syllable counting, and rhyme generation \citep{suvarna2024,koriyama2026}. These abilities matter for speech synthesis, speech recognition, and pronunciation lexicon construction, while phonemic notation also supports pronunciation teaching \citep{mompean2021}, language documentation \citep{michaud2018}, and cross-script prompting \citep{nguyen2025}. These capabilities, however, remain imperfect and insufficiently evaluated across languages. Single-language studies of English, Persian, and Japanese reveal substantial phonological errors and benefits from language-specific prompting, dictionaries, or morphological analysis \citep{qharabagh2024,koriyama2026}, underscoring the need for systematic multilingual phonological evaluation. The recent benchmark mPhonBench evaluates LLMs on 10 tasks across 58 languages and finds a persistent disadvantage for underrepresented languages \citep{keller2026}. These results motivate broader language coverage and a closer analysis of disparities associated with resource level, writing system, and language family. However, mPhonBench does not assess whether models' self-reported confidence reliably signals transcription errors. Nor does it cover closed commercial models, systematically vary provider-specific reasoning-effort parameters, or test comprehension of connected text rendered entirely in IPA.

A large-scale evaluation is therefore needed, particularly as models and inference paradigms continue to evolve rapidly, to determine how multilingual phonological disparities change with the model and the way it is used. Larger models do not benefit all languages equally: in factual question answering across Indic languages, low-resource languages gain less from scaling than English \citep{rohera2025}. Reasoning may also change the picture: the benefits of chain-of-thought prompting depend strongly on the task \citep{sprague2024}, leaving its implications for phonological equity uncertain. In-context examples are another common remedy, yet few-shot performance can remain weak in low-resource languages \citep{asai2024}. Users also need to know when an output should not be trusted. Verbalized confidence can provide a useful uncertainty signal, but prior work documents cross-lingual calibration disparities in question answering \citep{zhou2026}. Whether verbalized confidence reliably reflects multilingual phonological correctness therefore remains an open question. We therefore ask four research questions:
\begin{itemize}
    \item \textbf{RQ1.} How unequal is LLM grapheme-to-phoneme performance across languages, and how is this disparity associated with resource level, script, and language family?
    \item \textbf{RQ2.} To what extent do verbalized confidence scores reliably reflect transcription correctness across languages?
    \item \textbf{RQ3.} How do model upgrades, few-shot prompting, and reasoning effort affect average G2P performance and cross-lingual disparities?
    \item \textbf{RQ4.} How does reading-comprehension accuracy change across languages when passages, questions, and answer options are rendered in broad IPA, and how are these changes associated with word-level G2P error?
\end{itemize}

\begin{figure}[tbp]\centering

\includegraphics[width=\linewidth]{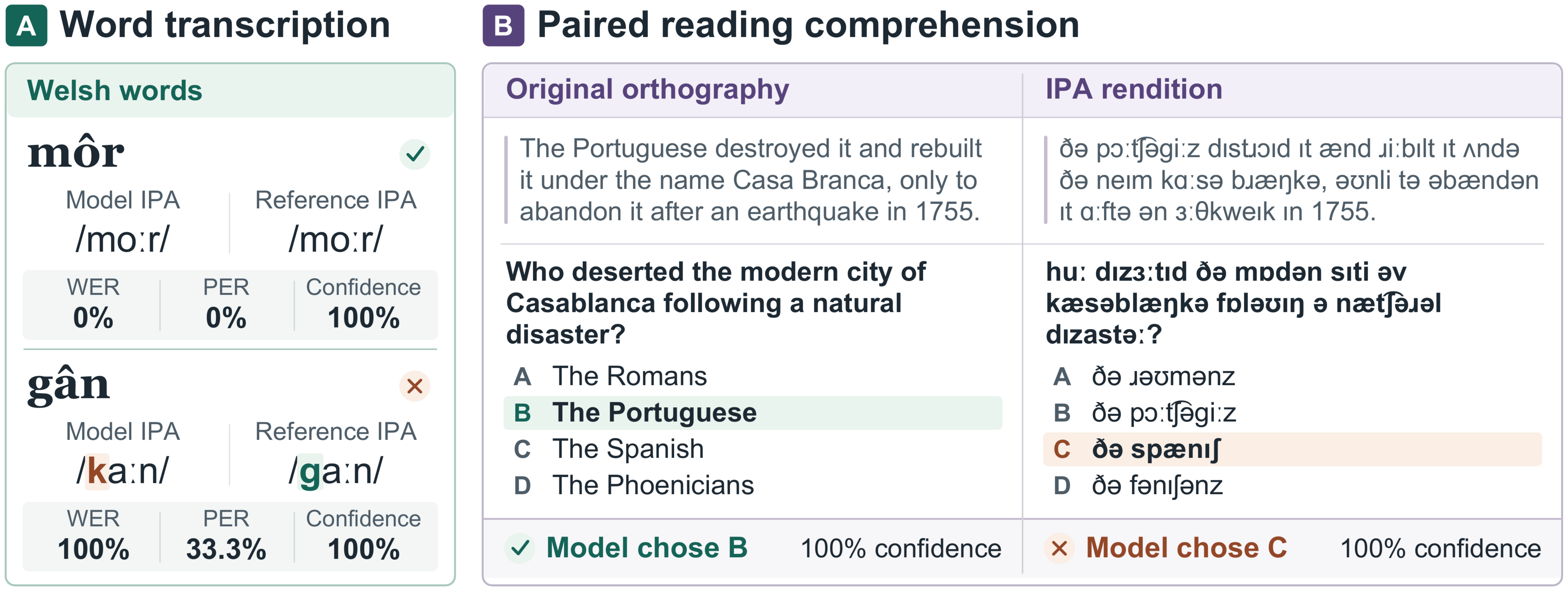}\caption{The two tasks, illustrated for Welsh and English. (A) Word transcription: the model writes IPA for a word and states its confidence, and the output is scored by word error (WER) and phoneme error (PER). (B) Paired reading comprehension: the same passage, question, and options are given in the original orthography and in an IPA rendition, and the drop in accuracy between the two conditions is the IPA loss.}\label{fig:1}\end{figure}

To answer these questions, we evaluate nine LLMs from the Qwen, GLM, and GPT families using two complementary tasks. For G2P, models transcribe words into broad IPA across 108 languages and report their confidence (Figure~\ref{fig:1}A). For contextual comprehension, six LLMs answer matched items in standard orthography and with all item components rendered in broad IPA across 60 languages (Figure~\ref{fig:1}B). Holding test items fixed, we compare zero-shot and five-shot prompting, model upgrades, and provider-specific reasoning-effort settings. To assess cross-lingual equity, we report mean performance, variation across languages, and changes in low-tier error and the Low--High gap. We distinguish phoneme edits from exact word matches and examine how confidence relates to both.

The core models struggle with almost the same languages and have substantially higher transcription error in low-resource languages, with language family accounting for the largest share of explained G2P error variance. High-confidence transcriptions are especially unreliable in the low-resource tier, even though that tier has lower aggregate calibration error. Five-shot examples reduce the estimated Low--High gap in phoneme error in every core model. The GPT-6 Luna to Sol upgrade narrows this gap and widens the gap in exact-match word error. Higher reasoning effort can also narrow a gap by increasing error in the better-served tier.
Finally, all six models lose accuracy when entire reading-comprehension items are rendered in IPA. Languages with higher G2P error tend to show larger losses. The main contributions of this paper are:
\begin{itemize}
    \item A large-scale evaluation of multilingual phonological competence in LLMs, covering word transcription in 108 languages and paired orthographic and full-item IPA reading comprehension in 60, which shows how this competence differs across languages and where it falls short.\footnote{We estimate the commercial cost of the LLM evaluations at about US\$3,000 (\hyperlink{evalcost}{Appendix~B}).}
    \item An assessment of verbalized confidence in structured phonological production that distinguishes exactness from phoneme-level closeness and examines how reliable confident predictions are.
    \item A systematic comparison of multiple advanced models under various settings, showing the phonological competence of recent frontier models and how model upgrades, few-shot prompting, and reasoning effort affect both average performance and cross-lingual disparities.
    \item We construct and release a multilingual phonological evaluation dataset comprising 676,800 responses from nine LLMs: 604,800 G2P responses across 108 languages and 72,000 reading-comprehension responses to paired orthographic and IPA inputs across 60 languages.\footnote{The dataset and scripts are publicly available at    \textit{\url{https://github.com/lichee7/LLM-Multilingual-IPA}}.}
\end{itemize}

\section{Related Work}
\label{sec:2}

This study sits where five lines of work meet: G2P conversion (2.1), the phonological knowledge of LLMs (2.2), cross-lingual inequity and its mitigation (2.3), the calibration of model confidence (2.4), and critical work on language technology, power, and labor (2.5). Each line has studied part of the problem, but none has asked how the phonological ability of LLMs, its self-assessment, and its response to common techniques are distributed across a large, typologically diverse set of languages.

\subsection{Grapheme-to-Phoneme Conversion}

G2P converts the written form of a word into a phonemic representation of its pronunciation \citep{bisani2008,peters2017}. It is a standard component of speech synthesis and recognition, and it is harder where spelling departs further from pronunciation. In multilingual work, the output is often written in the International Phonetic Alphabet (IPA), a common set of symbols for describing speech sounds across languages \citep{ipa1999}. An IPA transcription can be broad (phonemic), recording only the contrasts that distinguish words in a language, or narrow (phonetic), recording finer detail. This study uses broad transcription.

Turning spelling into sound requires knowledge of each language, and methods differ in how they obtain it. In rule-based systems it is written by hand, from early letter-to-sound rules for English \citep{elovitz1976} to Epitran, which maps text to IPA in many languages \citep{mortensen2018}. Data-driven systems instead learn it from pronunciation data, using neural networks \citep{sejnowski1987} or joint-sequence models of paired letters and phonemes \citep{bisani2008}. For languages with little or no data, knowledge has been transferred from other languages, by adapting weighted finite-state models \citep{deri2016} or by training one neural model on many languages \citep{peters2017}. CharsiuG2P, a byte-level model trained on about 100 languages \citep{zhu2022}, follows the latter approach and serves as our specialist baseline. Coverage has thus broadened, but it still rests on language-specific knowledge that someone has to produce.

Open datasets and shared tasks have made much of this knowledge reusable and system performance comparable. WikiPron collects pronunciations for hundreds of languages from Wiktionary \citep{lee2020}, and the SIGMORPHON shared tasks of 2020 and 2021 used such data to benchmark multilingual G2P by word error rate (WER) and phoneme error rate (PER) \citep{gorman2020,ashby2021}. The data are not uniform, however. Depending on the language, transcriptions are entered by volunteers or generated by scripts \citep{gorman2020}, and conventions for tie bars, length, and tone vary.

\subsection{Phonological Knowledge in LLMs}

Because dedicated G2P systems and curated pronunciation lexicons remain unavailable for most languages, general-purpose LLMs are increasingly turned to as prompted alternatives that bypass explicit rule-writing and supervised training. Single-language studies show that LLMs hold usable but imperfect phonological knowledge, and that their strongest results often depend on language-specific scaffolding. In English, PhonologyBench tests G2P, syllable counting, and rhyme generation on roughly 4,000 items and finds substantial room for improvement across all three \citep{suvarna2024}. In Persian, raw LLM outputs trail conventional G2P tools, surpassing them only when paired with tailored prompting and dictionary-based post-processing \citep{qharabagh2024}. In Japanese, larger and language-specialized models surpass conventional baselines on kana reading, especially when LLMs perform morphological analysis ahead of rule-based conversion \citep{koriyama2026}, yet still struggle with context-dependent kanji readings on YOMI-Bench \citep{mibayashi2026}. These studies examine well-resourced languages in isolation and often rely on external dictionaries or analyzers unavailable for other languages. As a result, they cannot show whether the same models fail systematically across languages.

Moving beyond single languages, the broadest multilingual phonology benchmark for LLMs to date, mPhonBench, shows that underrepresented languages pay a persistent penalty \citep{keller2026}. Probing text-only and speech-augmented LLMs across 10 phonological tasks in 58 languages and 19 scripts drawn partly from WikiPron, it finds that underrepresented languages score lower, that few-shot examples narrow but do not close the gap, and that models make little use of general phonological descriptions provided in context. Although mPhonBench evaluates multiple model sizes and prompting regimes, it does not quantify cross-lingual disparity with explicit inequality metrics or test how these interventions redistribute error across resource tiers and typological boundaries.

A related line of work examines IPA as an input to LLMs, but chiefly as an auxiliary aid to orthography rather than as text to be understood on its own. \citet{nguyen2025} show that LLMs underperform on non-Latin-script languages by up to 29 points, and that two strategies narrow this gap: augmenting prompts with IPA and selecting in-context examples by IPA similarity. Removing the native script, however, degrades accuracy, indicating that IPA functions as a complement rather than a standalone medium. Earlier work on multilingual encoders reported analogous script effects, with transliteration into Latin script or romanization-based adaptation aiding languages written in unfamiliar scripts \citep{muller2021,purkayastha2023}.
Phonological benchmarks similarly emphasize word-level production over decoding connected phonemic text. Together, these gaps motivate our two-task design: we extend multilingual G2P evaluation to nearly twice as many languages as mPhonBench, pair explicit inequality metrics with systematic comparisons of improvement techniques (RQ1 and RQ3), and test how language-level word transcription error relates to accuracy losses when entire reading-comprehension items are rendered in IPA (RQ4).

\subsection{Cross-lingual Inequity and Mitigation}

The phonological disparities emerging in LLM evaluations reflect broader cross-lingual inequities rooted in unequal digital resources and manifested across downstream NLP tasks. Resource taxonomies show that most of the world's languages possess minimal labeled or unlabeled corpora \citep{joshi2020}. More recently, composite indices such as ABAQUS have moved beyond coarse binary labels. ABAQUS quantifies the imbalance for over 8,000 languages across six dimensions: corpora, models, benchmarks, grammars, dictionaries, and parallel data \citep{massoud2026}. Even where web-crawled data exist for low-resource languages, surveys document disproportionately severe noise and language-identification errors \citep{haddow2022}. Crucially, these disparities are not accidental: \citet{blasi2022} demonstrate that the global utility of language technologies systematically tracks speakers' economic weight and demographic concentration rather than linguistic need. Across NLP tasks, such upstream imbalances translate into both unequal accuracy and biased outputs: LLMs answer factual and locally grounded questions less accurately outside English \citep{zhang2023,hupkes2026} and exhibit pronounced gaps in cultural awareness across languages \citep{pawar2025}. Even when prompted in non-English languages, LLMs remain anchored to the defaults of a small set of dominant languages and cultures \citep{bulte2026}. Surveys of bias and fairness further emphasize that evaluation and mitigation have concentrated overwhelmingly on English, leaving cross-lingual harms underexamined \citep{gallegos2024}.

Digital resource availability, however, is only one factor; evidence linking model performance to writing systems and linguistic typology also informs our choice of language variables. At the script level, non-Latin and underrepresented writing systems suffer from uneven tokenization that inflates sequence lengths, raises inference costs, and degrades output quality \citep{petrov2023,ahia2023}, alongside sparse pretraining exposure \citep{muller2021}. Scripts also vary sharply in orthographic depth, the degree to which written forms map transparently onto pronunciation \citep{katz1992,daniels1996,sproat2000}. Consequently, opaque and logographic systems require far greater lexical memorization than transparent alphabets. At the genealogical and typological level, structural distance from the Indo-European languages dominating pretraining constrains cross-lingual generalization \citep{ponti2019,lauscher2020}, and recent work underscores that accounting for phylogenetic and typological diversity is essential to valid multilingual evaluation \citep{ploeger2026}. Because resource level, script, and language family co-vary in practice, we model them jointly and examine their associations with G2P error.

How such disparities are measured also shapes whether progress is judged equitable. Multilingual benchmarks typically report a single macro-average and note cross-lingual variance only informally, making systems difficult to compare on fairness. \citet{hu2025} address this limitation by separating realized performance from each language's attainable potential and summarizing fairness through cross-lingual dispersion, showing that a higher mean does not imply a fairer distribution across languages. Because even a single gap metric can obscure whether an intervention genuinely aids the worst-served languages or leaves their relative error burden intact, we pair cross-lingual standard deviation with the Low--High resource-tier gap, the absolute error of the worst-served tier, and proportional error-versus-accuracy ratios.

This distributional lens is particularly needed because little is known about how standard techniques for improving LLM performance allocate their gains across languages. Existing evidence suggests that common interventions distribute benefits unevenly and depend on task structure. For model scaling, larger models improve factual question answering across English and 19 Indic languages on average, yet low-resource Indic languages gain far less than high-resource ones \citep{rohera2025}. For in-context learning, as noted in Section~2.2, few-shot examples in phonology reduce the penalty borne by underrepresented languages, although the gap persists \citep{keller2026}. For test-time reasoning, chain-of-thought prompting helps mainly on mathematical and symbolic tasks rather than knowledge-intensive ones \citep{sprague2024}, leaving open whether greater reasoning effort assists pronunciation or widens disparities across languages. Yet few studies have systematically evaluated these common techniques within a unified distributional framework to test whether each narrows, widens, or merely redistributes cross-lingual phonological error.

\subsection{Confidence and Calibration}

When cross-lingual errors persist even under common improvement techniques, whether users can safely rely on an LLM depends heavily on whether the model signals its own uncertainty reliably. A model is calibrated when its stated confidence matches its empirical accuracy, typically summarized by expected calibration error (ECE), the weighted gap between confidence and accuracy across confidence bins \citep{guo2017}. Modern neural networks are often poorly calibrated and overconfident \citep{guo2017}. For LLMs, \citet{kadavath2022} show that models can, to some extent, evaluate the correctness of their own answers, and \citet{tian2023} find that for RLHF-tuned models, confidence expressed in words can be better calibrated than raw token probabilities. Nevertheless, end users primarily see the uncertainty signal conveyed by verbalized confidence, which remains prone to systematic overconfidence \citep{xiong2024}. These findings, however, come predominantly from English question answering.

Calibration degrades outside English, and the gap tends to widen with distance from well-resourced languages. Prior to LLMs, \citet{ahuja2022} showed that massively multilingual encoders were worse calibrated on low-resource languages and languages distant from English across classification and question-answering benchmarks. Among LLMs, \citet{krause2023} found GPT-3.5 consistently overconfident on closed-book questions across six languages including Amharic and Hindi, with stated confidence largely decoupled from correctness; \citet{yang2023} similarly documented poor multilingual QA calibration, with in-context examples helping primarily open models. In the broadest evaluation to date, spanning eight model families and over 100 languages, \citet{zhou2026} found non-English languages consistently less accurate and worse calibrated, for example, LLaMA3 averaged 23.1\% ECE outside English versus 4.6\% in English, with calibration gaps narrowing as multilingual pretraining coverage increased.

There remain two limitations. First, multilingual evaluations of LLM verbalized confidence have focused primarily on discrete, binary-correctness tasks such as question answering, leaving open how confidence behaves in structured phonological production, where a transcription may fail exact-match criteria while remaining phonemically close to the target. Second, existing multilingual work relies largely on aggregate ECE and discrimination scores, which can mask two risks salient to underserved users: whether predictions issued with near-certainty are actually trustworthy, and whether aggregate calibration error remains informative when confidence distributions shift sharply across resource tiers.

\subsection{Language Technology, Power, and Labor}

Unequal performance and unreliable uncertainty signals do not operate in a social vacuum; their consequences depend on linguistic hierarchies and local linguistic authority. Research in NLP argues that language technologies are never neutral about which languages and varieties they treat as standard. \citet{blodgett2020} show that studies of algorithmic bias frequently leave underlying power relations unexamined by failing to specify what kinds of system behavior are harmful, whom they harm, and why. The authors emphasize that treating dominant linguistic practices as unmarked defaults reinforces existing social hierarchies. Focusing on marginalized speech communities, \citet{bird2020} argues that language technologies built from outside without community participation risk displacing local linguistic authority and extracting data without accountability to speakers. These critiques bear directly on pronunciation technology, where defining a standard transcription is itself a question of linguistic authority.

A parallel strand of work highlights the human labor and provenance behind language resources. Whether built through paid crowdsourcing, which raises ethical obligations extending beyond compensation to autonomy and recognition \citep{shmueli2021}, or through unpaid volunteer editing, multilingual benchmarks rest on human expertise that is rarely foregrounded in technical evaluations. \citet{bender2018} accordingly advocate explicit documentation of dataset provenance, annotator populations, and represented varieties as a precondition for both scientific validity and ethical accountability. Crucially, participatory initiatives for under-resourced languages emphasize that improving coverage requires involving speakers in decisions over collection, use, and governance \citep{nekoto2020,bird2020}.

\section{Materials and Experimental Design}
\label{sec:3}

\begin{figure}[tbp]
\centering
\includegraphics[width=\linewidth]{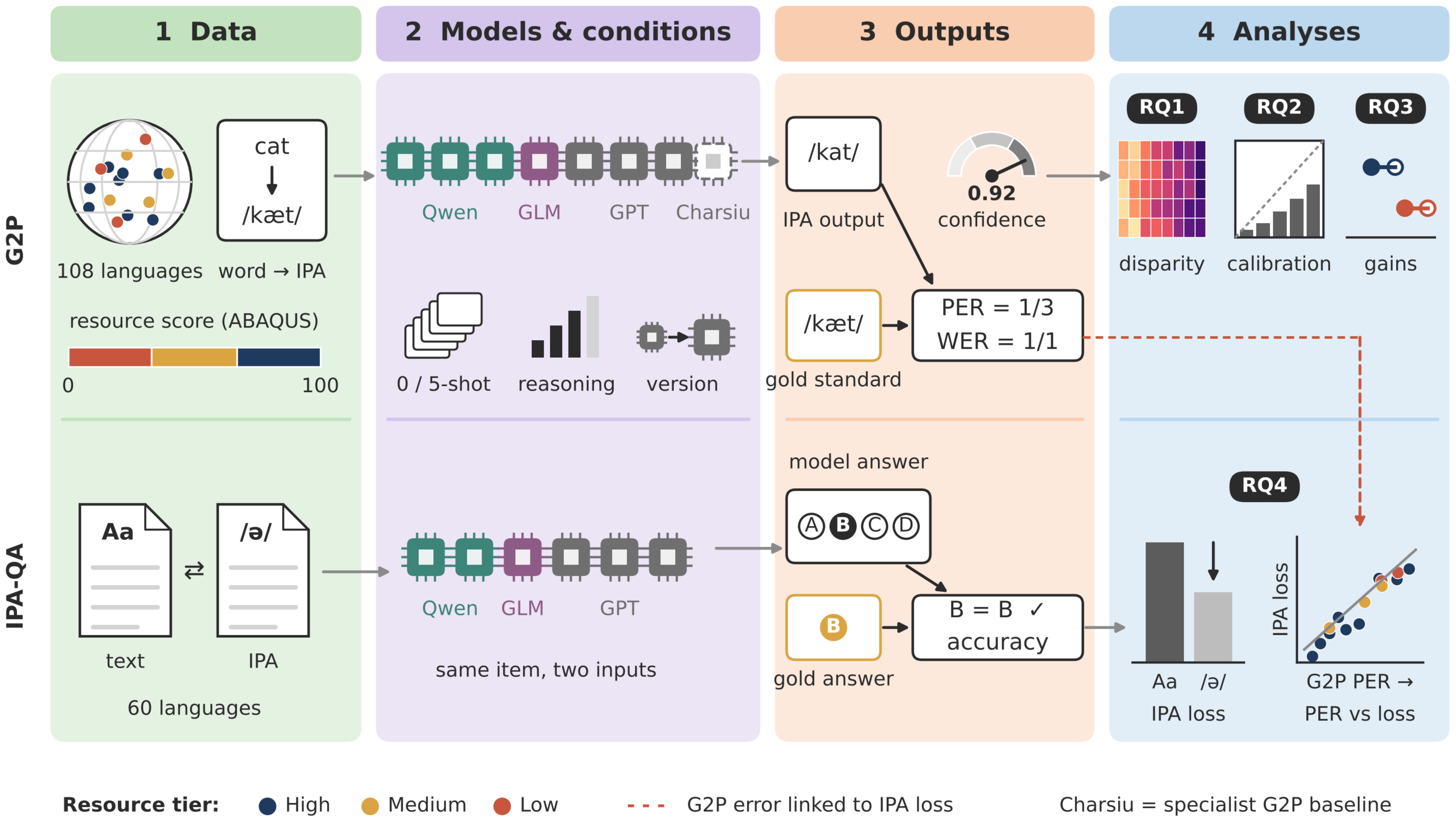}
\caption{Study design. Top row: word-level G2P in 108 languages. Nine LLMs (seven core models plus two GPT version-step models) and the specialist baseline CharsiuG2P transcribe each word under shot, reasoning-effort, and model-version conditions. Each IPA output, with its verbalized confidence score, is scored against the gold transcription as PER and WER (RQ1--RQ3). Bottom row: paired reading comprehension in 60 languages. Six LLMs choose one of four options (A--D) for the same item in standard orthography and in IPA. Each choice is checked against the gold answer to give accuracy, and the loss under IPA is related to G2P error (RQ4).}
\label{fig:2}
\end{figure}

We evaluate LLM phonological ability with two linked tasks: word-level grapheme-to-phoneme conversion (G2P) in 108 languages and paired orthography-versus-IPA reading comprehension (IPA-QA) in 60 of them. Both tasks use the same resource tiers, script categories, and language families, so their disparities can be compared directly. Figure~\ref{fig:2} shows the experimental design. Section~3.1 describes the tasks and data, 3.2 the language sample and its annotation, 3.3 the models and settings, 3.4 the metrics, and 3.5 the statistical analysis.

\subsection{Tasks and Data}
\label{sec:tasks}

\paragraph{G2P}
The first task tests whether a model can produce the broad (phonemic) IPA transcription of an isolated word. Words and reference pronunciations come from WikiPron \citep{lee2020}, a multilingual pronunciation database extracted from Wiktionary. After removing duplicate orthographic forms and malformed entries, we build a fixed test set of 200 distinct word forms per language (21,600 words across 108 languages). We keep every attested broad pronunciation of each word so that legitimate variants in the source are not scored as errors. Averaged across languages, the test words have 6.0 reference phonemes, and 13.3\% have two or more attested references.
Reference strings follow SIGMORPHON broad-phonemic conventions \citep{gorman2020} and undergo the same normalization as model outputs before scoring.

\paragraph{IPA-QA}
The second task compares accuracy on matched reading-comprehension items in standard orthography and with the entire item rendered in broad IPA. Items come from Belebele \citep{bandarkar2024}, a parallel multiple-choice reading-comprehension benchmark covering 122 language variants. We use the 60 languages that overlap with our G2P sample, drawing 100 parallel items per language from 50 passages (two questions per passage; 6,000 items per input condition). Each item consists of a passage, a question, and four answer options (A--D). In the \textit{Orthography} condition, all components are presented in the original script. In the \textit{IPA} condition, all components are converted to broad IPA and the original answer key is retained. GPT-6 Astra produced the initial IPA renderings. Preparation included checks against each language's WikiPron phoneme inventory and conventions for tone and length, followed by manual inspection and revision.
Before evaluation, automated checks verified structural correspondence between the two versions. Each IPA item matched its orthographic counterpart in item identifier, language code, number of options, and gold label. The checks also verified that the passage, question, and all four options contained non-empty phonemic output.

\begin{table}[tbp]
\caption{Overview of the language sample: the 108-language G2P sample and the 60-language IPA-QA subset by resource tier, writing-system category, and family. Score ranges are observed ABAQUS scores. Other pools Austroasiatic, Basque (isolate), Eskimo-Aleut, Kra-Dai, Mongolic-Khitan, and Turkic.}
\label{tab:1}
\centering
\fontsize{8.5}{10.5}\selectfont
\setlength{\tabcolsep}{2.5pt}
\renewcommand{\arraystretch}{1.13}
\begin{tabular}{@{}P{0.40\dimexpr\linewidth-15.0pt\relax}P{0.19\dimexpr\linewidth-15.0pt\relax}P{0.19\dimexpr\linewidth-15.0pt\relax}P{0.22\dimexpr\linewidth-15.0pt\relax}@{}}
\toprule
\textbf{Dimension and category} & \textbf{G2P $n$ (\%)} & \textbf{IPA-QA $n$ (\%)} & \textbf{ABAQUS range} \\
\midrule
\addlinespace[4pt]
\multicolumn{4}{@{}l}{\textbf{Resource tier}} \\*
High $(67, 100]$ & 60 (55.6) & 51 (85.0) & 67.34--99.43 \\
Medium $[33, 67]$ & 29 (26.9) & 8 (13.3) & 35.42--66.91 \\
Low $[0, 33)$ & 19 (17.6) & 1 (1.7) & 0.00--31.37 \\
\addlinespace[4pt]
\multicolumn{4}{@{}l}{\textbf{Writing system}} \\*
Latin alphabet & 64 (59.3) & 33 (55.0) & 11.54--99.43 \\
Abugida & 17 (15.7) & 15 (25.0) & 43.23--89.53 \\
Logographic (Han) & 13 (12.0) & 1 (1.7) & 0.00--92.47 \\
Arabic/Hebrew & 10 (9.3) & 7 (11.7) & 12.31--91.88 \\
Non-Latin alphabet & 4 (3.7) & 4 (6.7) & 68.70--86.72 \\
\addlinespace[4pt]
\multicolumn{4}{@{}l}{\textbf{Language family}} \\*
Indo-European & 53 (49.1) & 31 (51.7) & 11.54--99.43 \\
Sino-Tibetan & 16 (14.8) & 3 (5.0) & 0.00--92.47 \\
Afro-Asiatic & 8 (7.4) & 6 (10.0) & 12.31--91.88 \\
Austronesian & 8 (7.4) & 5 (8.3) & 40.80--91.91 \\
Uralic & 6 (5.6) & 2 (3.3) & 14.91--82.51 \\
Atlantic-Congo & 4 (3.7) & 3 (5.0) & 62.89--87.78 \\
Dravidian & 4 (3.7) & 4 (6.7) & 83.09--87.67 \\
Other & 9 (8.3) & 6 (10.0) & 23.60--91.63 \\
\bottomrule
\end{tabular}
\end{table}

\subsection{Languages and Linguistic Features}
\label{sec:languages}

The sample is derived from WikiPron (Section~\ref{sec:tasks}). We first identified 122 WikiPron languages whose broad (phonemic) word lists each contained at least 1,000 distinct orthographic word forms after deduplication. After excluding 14 historical, extinct, or constructed languages, the final sample comprises 108 languages from 13 families or isolates and 21 writing systems (Table~\ref{tab:1}; the full inventory is in Appendix~A). Sixty of these languages correspond to language variants in Belebele and form the IPA-QA subset. Each language is annotated for resource availability, writing system, and language family. These are the predictors in the G2P analysis. We consider lexical tone qualitatively when discussing individual examples.

\paragraph{Resource availability}
We measure language resource availability with the ABAQUS composite index \citep{massoud2026}, which combines six dimensions (corpora, models, benchmarks, grammars, dictionaries, and parallel data) on a 0--100 scale. Languages are grouped into three tiers using equal-third cutoffs: Low $[0, 33)$, Medium $[33, 67]$ and High $(67, 100]$. We treat the tiers as analytical partitions of an index, not as properties of languages or communities.

\paragraph{Writing system}
The languages use 21 ISO 15924 scripts, which we group into five categories drawing on the writing-system typology of \citet{daniels1996} (see also \citealp{sproat2000}): Latin alphabet (the reference level), Non-Latin alphabet (Armenian, Cyrillic, Greek), Arabic/Hebrew, Abugida, and Logographic (Han). Alphabets are divided into Latin and non-Latin by script identity, because Latin accounts for 59.3\% of the sample and dominates LLM pretraining, making it an appropriate reference level for distinguishing script familiarity from alphabetic structure.

\paragraph{Language family}
The sample spans 13 language families or isolates according to Glottolog 5.0 \citep{hammarstrom2024glottolog}. The seven largest families in the G2P sample are modeled separately. The remaining six families or isolates, each represented by one to three languages, are pooled as Other (9 languages in G2P and 6 in IPA-QA) to avoid sparse cells. Indo-European is the reference level.

\subsection{Models and Experimental Settings}
\label{sec:models}

\paragraph{Models}
We evaluate nine LLMs. The core panel has seven models from three families: Qwen3.5-27B, Qwen3.8-27B, and Qwen3.8-Max (Qwen)\footnote{The model cards for Qwen3.5-27B and Qwen3.8-27B are at
\textit{\url{https://huggingface.co/Qwen/Qwen3.5-27B}} and
\textit{\url{https://huggingface.co/Qwen/Qwen3.8-27B}}.
For Qwen3.8-Max, see the public API documentation at
\textit{\url{https://docs.qwencloud.com/models/qwen3-8-max}} and the related open-weight release at
\textit{\url{https://huggingface.co/Qwen/Qwen3.8-2.4T-A95B}}.}; GLM-5.3-Flash (GLM)\footnote{The public weights are at
\textit{\url{https://huggingface.co/zai-org/GLM-5.3-Flash}}.
See the public Z.ai API documentation at
\textit{\url{https://docs.z.ai/guides/vlm/glm-5.3-flash}}.}; and GPT-6 Luna, GPT-6 Sol, and GPT-6.1 Terra (GPT).\footnote{For the GPT models, see the OpenAI Batch API guide at
\textit{\url{https://developers.openai.com/api/docs/guides/batch}} and the model documentation at
\textit{\url{https://developers.openai.com/api/docs/models}}.} All seven perform G2P, and all but Qwen3.5-27B also perform IPA-QA. Two further models, GPT-6.1 Sol and GPT-6.2 Sol, enter only the model-step comparison. As a specialist reference for G2P we run CharsiuG2P, a multilingual ByT5-based model \citep{zhu2022} trained on 45 of our 108 languages; the other 63 are zero-shot for it.\footnote{CharsiuG2P checkpoints are listed at
\textit{\url{https://huggingface.co/models?author=charsiu&search=g2p_multilingual}}.}
Table~\ref{tab:2} (Appendix~B) gives model identifiers, access routes, call dates, and the conditions run for each model.

\paragraph{Prompts and replies}
Each task uses a fixed prompt template (Appendix~B). The G2P prompt names the language, its ISO~639-3 code, script, and variety, and asks for a broad, Wiktionary-style transcription written as space-separated phonemes, keeping phonemic tone and length but omitting stress marks, syllable boundaries, slashes, and brackets. It also asks for a confidence score from 0 to 100, defined as ``your estimated probability that the transcription is a correct pronunciation of the word in the specified variety''. The reply is a JSON object with these two fields, and a model may abstain by returning a null transcription with confidence 0. The IPA-QA prompt names the language and the input form (native script or broad IPA), gives the passage, question, and four options, and asks for one option letter and a confidence score; the latter is not analyzed here. All calls use temperature 0, except GPT runs with reasoning enabled, whose API does not accept the parameter.

\paragraph{Conditions}
Three factors are varied while the test items stay fixed.

\begin{itemize}
\item \textbf{In-context examples.} All core models run G2P at 0-shot and 5-shot. At 5-shot, five (word, IPA) pairs in the target language precede the word. They were selected from WikiPron, are identical in content and order for all models, and are excluded from the test set. 
\item \textbf{Reasoning effort.} Effort is set through each provider's 'own parameter, with prompts unchanged. Qwen3.8-27B (off, low, medium, xhigh) and GLM-5.3-Flash (off, low, high) are crossed with shot; GPT-6.1 Terra (off, low, high) is varied at 0-shot only. Effort labels are provider-specific and are not comparable across families.
\item \textbf{Model steps.} At 0-shot we compare Qwen3.5-27B $\rightarrow$ Qwen3.8-27B $\rightarrow$ Qwen3.8-Max and GPT-6 Luna $\rightarrow$ GPT-6 Sol $\rightarrow$ GPT-6.1 Terra with reasoning off, and GPT-6.1 Terra $\rightarrow$ GPT-6.1 Sol $\rightarrow$ GPT-6.2 Sol at low reasoning. 
\end{itemize}

Altogether, the design comprises 28 LLM G2P runs (604,800 word-level responses), six IPA-QA runs (72,000 item-level responses) and one CharsiuG2P run (21,600 words).

\subsection{Evaluation Metrics}
\label{sec:metrics}

For performance summaries, we compute task scores by model and language and give each language equal weight ($n = 108$ in G2P, $n = 60$ in IPA-QA).

\paragraph{Transcription accuracy}
Predictions and references are compared as sequences of space-separated phoneme tokens. For each word $w$ we take $r^{*}_{w}$, the attested pronunciation closest to the prediction $\hat{y}_{w}$ in Levenshtein distance $d$. The phoneme error rate (PER) of a language pools edits over its 200 words:
\begin{equation}
\mathrm{PER} = 100 \times \frac{\sum_{w=1}^{200} d(\hat{y}_{w}, r^{*}_{w})}{\sum_{w=1}^{200} \lvert r^{*}_{w} \rvert}
\end{equation}
Word error rate (WER) is the percentage of words whose transcription matches none of the attested pronunciations. We report both because a single difference in notation fails the whole word under WER but costs one edit under PER. 

\paragraph{Comprehension}
IPA-QA accuracy is the percentage of items answered correctly. The IPA loss $\Delta$ is a language's accuracy in orthography minus its accuracy under full-item IPA rendering, in percentage points. A positive value indicates lower accuracy in the IPA condition.

\paragraph{Confidence}
Confidence metrics use responses with a recorded numerical score, including abstentions scored at zero. Correctness is defined by exact match.
\begin{itemize}
\item \textbf{ECE} (expected calibration error) is the absolute difference between mean confidence and accuracy within each of 10 equal-width bins, averaged with weights proportional to bin counts.
\item \textbf{AUROC} measures how often a correct response ranks above an incorrect one, counting ties as half. It requires both outcomes.
\item \textbf{Acc@90} is exact-match accuracy among responses with confidence at least 90\%. It requires at least one such response.
\item \textbf{Coverage@90} is the share of responses with a recorded confidence score that reach that threshold.
\end{itemize}

\paragraph{Cross-lingual equity and disparity}
We assess cross-lingual equity through the distribution of task outcomes across languages, with particular attention to low-resource languages. The standard deviation (SD) of language-level scores summarizes dispersion across all sampled languages. For G2P, we report the Low-tier error and the Low--High gap for both PER and WER. Changes in Low-tier error show whether that group improves. The gap, defined as the Low-tier mean minus the High-tier mean, gives the difference in percentage points between the two groups. A positive gap indicates higher error in the Low tier. We interpret changes in both tiers alongside the change in the gap ($\Delta$Gap, after minus before) to distinguish catch-up from leveling down, where the gap narrows as the better-served group's performance deteriorates \citep{mittelstadt2023}. Appendix Table~\ref{tab:C2} provides supplementary Low $\div$ High ratios for PER and its arithmetic complement, $100 - \mathrm{PER}$. Because insertions can push PER above 100\%, we treat the complement as a descriptive transformation.

\subsection{Statistical Analysis}
\label{sec:statistics}

G2P analyses use the seven core models at 0-shot with reasoning off, IPA-QA analyses use six models at 0-shot, and 95\% intervals are percentile intervals from 2,000 bootstrap resamples of languages, paired when conditions are compared. Analyses were run in R 4.6.1.

\paragraph{Group differences}
A Friedman test assesses whether G2P error differs across the $k = 108$ languages, and Kendall's $W = \chi^2_F/[b(k-1)]$ whether the $b = 7$ models rank them alike. Kruskal--Wallis tests compare resource tiers on error and on the four confidence measures (Holm-adjusted across measures), followed by Holm-adjusted Dunn tests. A separate Kruskal--Wallis test compares language-level IPA loss across the writing-system categories represented in the IPA-QA subset.

\paragraph{Paired comparisons}
Wilcoxon signed-rank tests over languages compare each LLM with CharsiuG2P, the conditions in Section~\ref{sec:models}, and orthography with IPA. $p$-values are Holm-adjusted within each family: LLM--CharsiuG2P comparisons within its supported and unsupported languages; model steps; shot contrasts; adjacent and end-to-end effort contrasts, separately at 0-shot and 5-shot; and the six IPA-QA models. Friedman tests also compare the 0-shot effort levels within each model. Changes in disparity ($\Delta$SD, $\Delta$Gap) are assessed with bootstrap intervals, with an additional Bonferroni adjustment for five-shot gaps. For IPA-QA, results are checked against ceiling effects on the log-odds scale, $\operatorname{logit}\{(k+0.5)/101\}$, where $k$ is the number of items answered correctly.

\paragraph{Sources of variation}
For G2P, we fit a linear mixed model with random intercepts for language and LLM:
\begin{center}
\texttt{PER \textasciitilde{} tier + script + family + (1 | language) + (1 | model)}
\end{center}
For each predictor block, we use a likelihood-ratio test to assess its additional association with PER given the other blocks (Holm-adjusted). Separately, a Shapley decomposition of $R^2$ \citep{gromping2007} allocates the explained variance in language-mean PER and WER among the three blocks. For IPA-QA, we fit a binomial generalized linear mixed model (GLMM) to each LLM's item responses:
\begin{center}
\texttt{correct \textasciitilde{} input * language + (1 | item)}
\end{center}
A likelihood-ratio test against the model without the interaction shows whether the IPA effect differs across languages (Holm-adjusted across LLMs).

\paragraph{Associations}
Spearman correlations relate CharsiuG2P error to LLM error, and G2P error to IPA loss and accuracy (Holm-adjusted). Regressions test whether PER explains IPA loss beyond script and family, and whether token inflation, the increase in prompt length under IPA, adds to PER.

\section{Results}
\label{sec:4}

The results describe a pattern of inequity seen from four angles, each bearing on who can rely on LLM phonological competence and who cannot. G2P error falls on the same languages in every model, so the burden is systematic rather than idiosyncratic to any one system (Section 4.1, RQ1). Across models, mean exact-match accuracy at reported confidence of at least 90\% is 39.9\%. The Low tier has both lower aggregate calibration error and lower high-confidence accuracy (Section 4.2, RQ2). Common techniques lower mean error but redistribute it unevenly: five-shot examples narrow the absolute gap, model upgrades and reasoning effort do not reliably do so, and none removes it, so improvement in average performance cannot be taken as evidence of fairer performance (Section 4.3, RQ3). Across the shared languages, higher G2P error is associated with larger accuracy losses under full-item IPA rendering (Section 4.4, RQ4).

\subsection{G2P Disparity across Different Languages}

\begin{figure}[!htbp]\centering

\includegraphics[width=\linewidth]{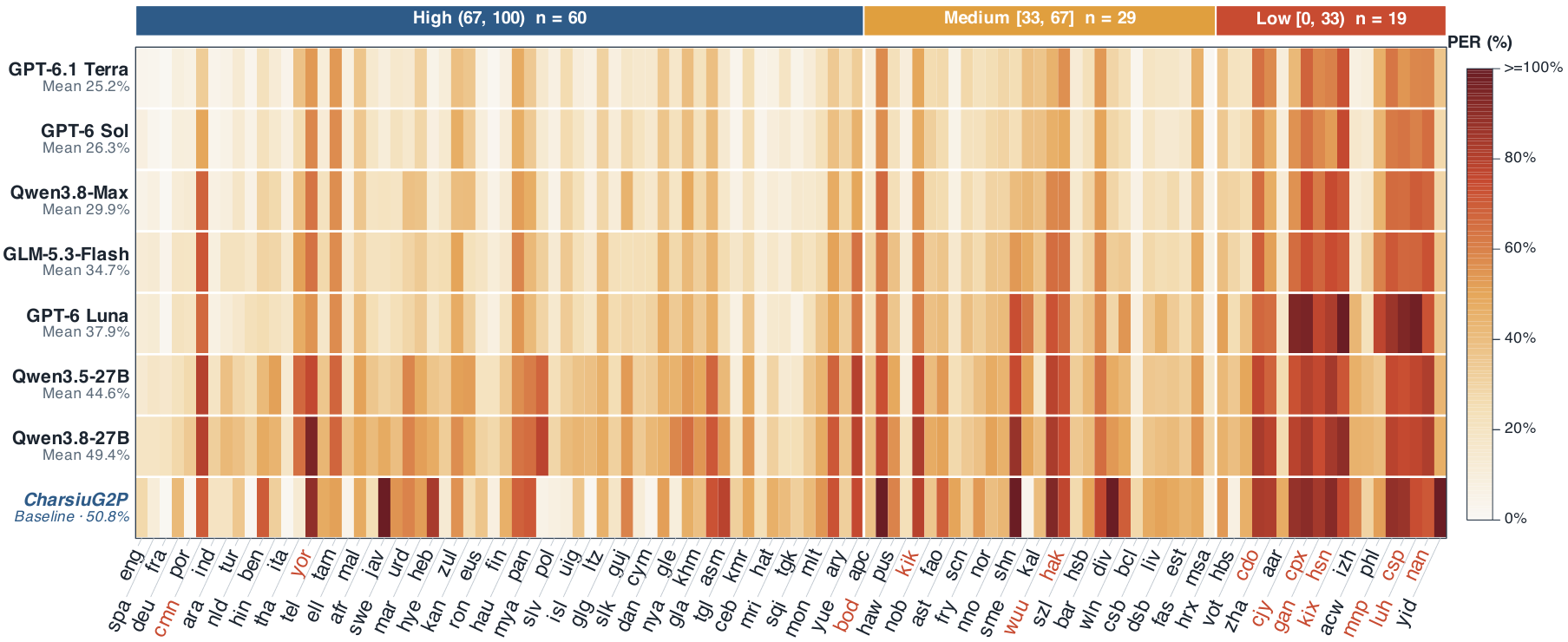}\caption{Zero-shot G2P PER (\%) for 108 languages (columns) in seven LLMs and the CharsiuG2P baseline (rows). Columns are grouped by ABAQUS tier and sorted by descending ABAQUS score within each tier. Rows are ordered by mean PER, and color is capped at 100\%. Red tick labels mark languages whose seven-model mean PER is at least 60\%.}\label{fig:3}\end{figure}

All seven models underserve the same languages, regardless of how strongly they perform on average. Figure~\ref{fig:3} shows the same vertical bands of high error in all seven rows. Error differs strongly across languages (Friedman $\chi$\textsuperscript{2}(107) = 681.42, p < .001), and the models rank the 108 languages almost identically (Kendall's W = 0.910; on WER, W = 0.904). Mean PER doubles across the panel, from 25.2\% for GPT-6.1 Terra to 49.4\% for Qwen3.8-27B, and the ranking stays the same. Models therefore differ in how much they get wrong, not in which languages they get wrong.

The languages with the highest observed errors are Sino-Tibetan. In the seven-model mean, PER varies 12.7-fold, from 6.2\% for French to 79.1\% for Khiamniungan Naga, and the five highest-error languages belong to this family. Several languages with high digital-resource scores also have high transcription errors. Mandarin incurs 64.4\% PER despite an ABAQUS score of 92.5, Yoruba 66.8\% at 87.8, and Zulu 47.7\% at 83.3. Conversely, the lowest-error languages after French are mostly Latin-script Austronesian languages with far more modest resources, including Medium-tier Central Bikol (ABAQUS 40.8) and Malay alongside Cebuano and Tagalog (7.5--10.4\% PER).

Comparing the LLMs with the supervised specialist CharsiuG2P shows that neither paradigm escapes coverage-driven disparities. CharsiuG2P's performance tracks its training coverage closely, averaging 29.7\% PER on its 45 training languages compared with 65.8\% on the remaining 63, where five languages exceed 100\% through insertion loops. Within those 45 supported languages, LLMs do not uniformly outperform the specialist: the seven-model mean (28.7\%) matches CharsiuG2P, with GPT-6 Sol and GPT-6.1 Terra significantly more accurate and both Qwen 27B models significantly less so (Appendix Table~\ref{tab:A2}). Outside CharsiuG2P's training set, every LLM significantly outperforms the specialist (seven-model mean 40.2\%, lower PER in 59 of 63 languages). Across all 108 languages, CharsiuG2P's PER correlates strongly with the LLM mean ($\rho$ = +0.694, p < .001), indicating that high error concentrates on broadly the same languages across both paradigms.

\begin{figure}[tbp]\centering

\includegraphics[width=\linewidth]{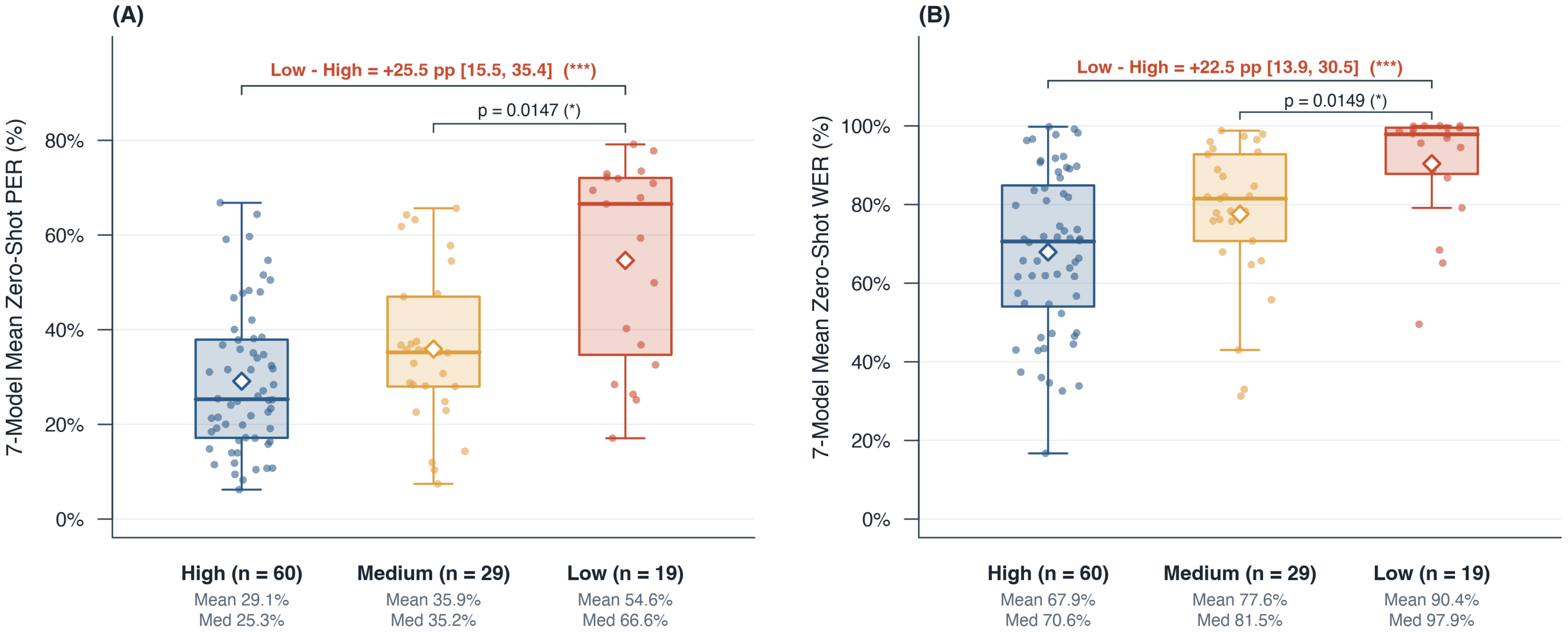}\caption{Seven-model mean zero-shot error by ABAQUS tier: (A) PER, (B) WER. Points are languages, boxes show quartiles and medians, and diamonds mark tier means; tier means and medians are printed below each box. Upper brackets give the Low--High gap with its 95\% language-bootstrap interval; lower brackets give the Holm-adjusted Dunn p-value for Medium versus Low. *** p < .001; * p < .05.}\label{fig:4}\end{figure}

To examine what underlies this shared disparity, we first group the 108 languages by digital-resource tier: across both PER and WER, error climbs from the High to the Low tier, penalizing Low-resource languages sharply relative to the other two tiers. Mean PER (Figure~\ref{fig:4}A) is 29.1\% in the High tier, 35.9\% in Medium, and 54.6\% in Low (Kruskal--Wallis H = 20.90, p < .001). The cross-lingual SD is 18.9 pp (95\% CI [16.8, 20.8]), and the Low--High gap is +25.5 pp [15.5, 35.4]. The Low tier differs significantly from High (Dunn $p_{\mathrm{Holm}}$ < .001) and Medium ($p_{\mathrm{Holm}}$ = .015), whereas High and Medium differ only marginally ($p_{\mathrm{Holm}}$ = .074). Exact-match WER shows the same ordering (67.9\%, 77.6\% and 90.4\%; H = 22.41, p < .001; Figure~\ref{fig:4}B), with a Low--High gap of +22.5 pp [13.9, 30.5]. This gap persists in every model, ranging from +19.5 pp for Qwen3.8-27B to +37.8 pp for GPT-6 Luna.

\begin{table}[tbp]
\caption{Linear mixed model of PER (pp): PER \textasciitilde{} tier + script + family + (1 | language) + (1 | model), REML (108 languages $\times$ 7 models). Reference levels: High tier, Latin alphabet, Indo-European. Block likelihood-ratio tests use ML fits, Holm-adjusted. Bold $\beta$: p < .05.}\label{tab:3}
\centering
\fontsize{8}{9.6}\selectfont
\setlength{\tabcolsep}{1.7pt}
\renewcommand{\arraystretch}{1.08}
\begin{tabular*}{0.94\linewidth}{@{\extracolsep{\fill}}lrrr@{\extracolsep{0pt},\,}r@{\extracolsep{\fill}\hspace{3.4pt}}rr@{}}
\toprule
\textbf{Predictor} & \textbf{$\beta$ (pp)} & \textbf{SE} &
\multicolumn{2}{c}{\textbf{95\% CI}} & \textbf{t} & \textbf{p} \\
\midrule
Intercept & 24.07 & 3.94 & [15.28 & 32.85] & 6.11 & < .001 \\
\addlinespace[2pt]
\multicolumn{7}{@{}l@{}}{\rlap{\makebox[0.94\linewidth][l]{\textbf{Resource tier} (vs. High)\hfill Block LRT\quad $\chi$\textsuperscript{2}(2) = 19.18, $p_{\mathrm{Holm}}$ < .001}}} \\
\quad Medium & \textbf{+8.05} & 2.51 & [+3.08 & +13.02] & 3.21 & .002 \\
\quad Low & \textbf{+12.76} & 3.41 & [+5.99 & +19.52] & 3.74 & < .001 \\
\addlinespace[2pt]
\multicolumn{7}{@{}l@{}}{\rlap{\makebox[0.94\linewidth][l]{\textbf{Writing system} (vs. Latin)\hfill Block LRT\quad $\chi$\textsuperscript{2}(4) = 7.62, $p_{\mathrm{Holm}}$ = .107}}} \\
\quad Abugida & \textbf{+8.66} & 3.49 & [+1.72 & +15.59] & 2.48 & .015 \\
\quad Logographic (Han) & +10.88 & 7.13 & [\ensuremath{-}3.28 & +25.05] & 1.53 & .131 \\
\quad Arabic / Hebrew & +0.69 & 4.17 & [\ensuremath{-}7.59 & +8.97] & 0.17 & .869 \\
\quad Non-Latin alphabet & +0.24 & 5.58 & [\ensuremath{-}10.83 & +11.31] & 0.04 & .966 \\
\addlinespace[2pt]
\multicolumn{7}{@{}l@{}}{\rlap{\makebox[0.94\linewidth][l]{\textbf{Language family} (vs. Indo-European)\hfill Block LRT\quad $\chi$\textsuperscript{2}(7) = 60.14, $p_{\mathrm{Holm}}$ < .001}}} \\
\quad Atlantic-Congo & \textbf{+30.07} & 5.49 & [+19.17 & +40.97] & 5.48 & < .001 \\
\quad Sino-Tibetan & \textbf{+23.76} & 6.59 & [+10.68 & +36.83] & 3.61 & < .001 \\
\quad Austronesian & \textbf{\ensuremath{-}16.12} & 4.01 & [\ensuremath{-}24.07 & \ensuremath{-}8.17] & \ensuremath{-}4.02 & < .001 \\
\quad Other (six small families and an isolate) & \textbf{+8.28} & 3.87 & [+0.60 & +15.96] & 2.14 & .035 \\
\quad Dravidian & +7.70 & 6.19 & [\ensuremath{-}4.59 & +19.99] & 1.24 & .217 \\
\quad Afro-Asiatic & \ensuremath{-}0.56 & 4.63 & [\ensuremath{-}9.75 & +8.62] & \ensuremath{-}0.12 & .903 \\
\quad Uralic & \ensuremath{-}2.75 & 4.67 & [\ensuremath{-}12.03 & +6.53] & \ensuremath{-}0.59 & .558 \\
\bottomrule
\end{tabular*}
\end{table}

In the joint model of resource tier, writing system, and language family, the likelihood-ratio tests provide evidence of additional associations for resource tier and language family. Conditional on script and family, Medium-tier languages incur 8.05 pp higher PER than High-tier ones and Low-tier languages 12.76 pp higher, roughly half the unadjusted Low--High gap (tier block $\chi$\textsuperscript{2}(2) = 19.18, $p_{\mathrm{Holm}}$ < .001; Table~\ref{tab:3}). The language-family block also improves model fit ($\chi$\textsuperscript{2}(7) = 60.14, $p_{\mathrm{Holm}}$ < .001), with the largest positive PER estimates for Atlantic-Congo (+30.07 pp) and Sino-Tibetan (+23.76 pp) and a negative estimate for Austronesian (\ensuremath{-}16.12 pp), all relative to Indo-European. Adding the writing-system block yields little improvement in fit once tier and family are included ($\chi$\textsuperscript{2}(4) = 7.62, $p_{\mathrm{Holm}}$ = .107), with only abugidas showing a nominal penalty relative to the Latin alphabet (+8.66 pp).

\begin{figure}[tbp]\centering

\includegraphics[width=\linewidth]{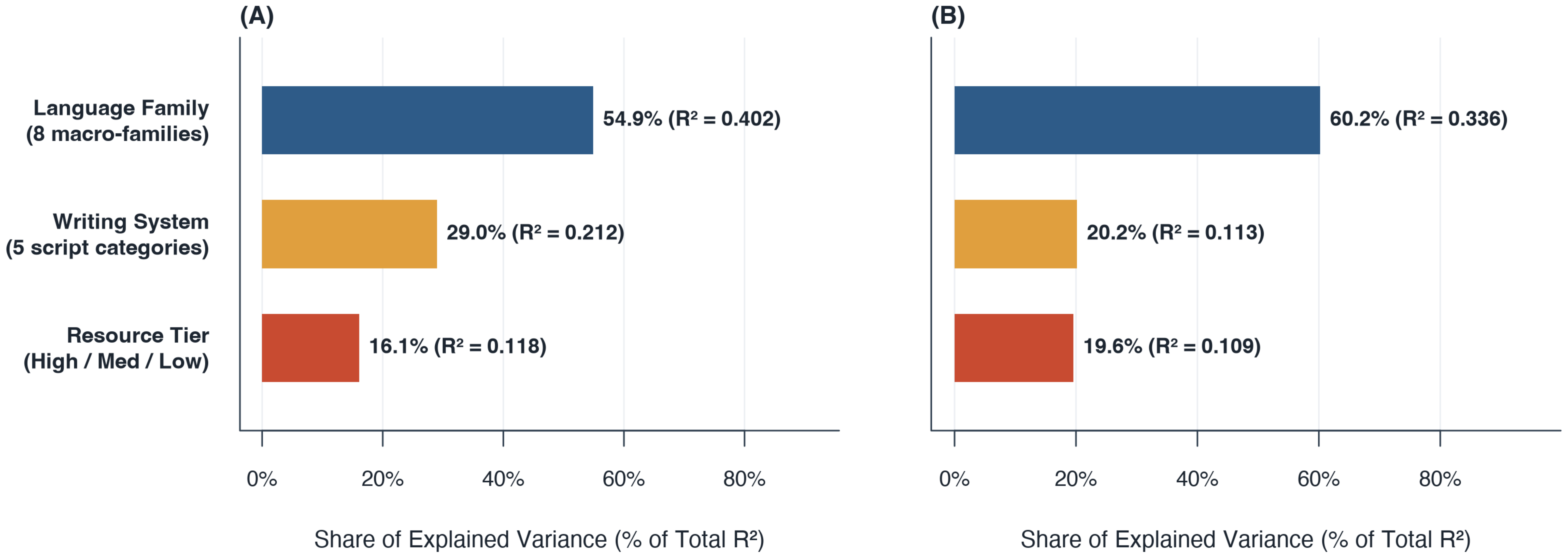}\caption{Three-block Shapley R\textsuperscript{2} decomposition of seven-model mean zero-shot error across 108 languages, with resource entered as the three ABAQUS tiers: (A) PER (total R\textsuperscript{2} = 0.732), (B) exact-match WER (total R\textsuperscript{2} = 0.558).}\label{fig:5}\end{figure}

The Shapley decomposition complements these conditional tests by allocating the variance jointly explained by the three predictors. Together, the three predictors explain 73.2\% of the cross-lingual variance in PER (Figure~\ref{fig:5}A), with language family accounting for 54.9\% of this explained variance, writing system for 29.0\% and resource tier for 16.1\%. On WER, total explained variance is lower (55.8\%; Figure~\ref{fig:5}B): family represents 60.2\%, and script and resource tier contribute almost equally (20.2\% and 19.6\%). The writing-system share is sensitive to the presence of the 13 Han-script languages, in which writing system and Sino-Tibetan ancestry closely coincide. After these languages are excluded, the share for family rises to 74.6\% on PER, script falls to 10.3\% and resource tier holds at 15.1\%; the corresponding WER shares are 69.4\%, 10.4\% and 20.2\%.

We repeat the PER decomposition eight times, omitting each language-family group in turn, including the pooled Other group (Table~\ref{tab:family-sensitivity}). Language family accounts for the largest share of explained variance in every subset (48.0\%--74.9\%). Excluding the 16 Sino-Tibetan languages produces the largest drop in the joint model's $R^2$, from 73.2\% to 48.1\%.

Taken together, zero-shot G2P disparities are large and shared across the models studied. Resource tier retains an association with PER in the joint model, and language family accounts for the largest share of explained variance.

\subsection{Reliability of Verbalized Confidence}

\begin{figure}[!htbp]\centering

\includegraphics[width=\linewidth]{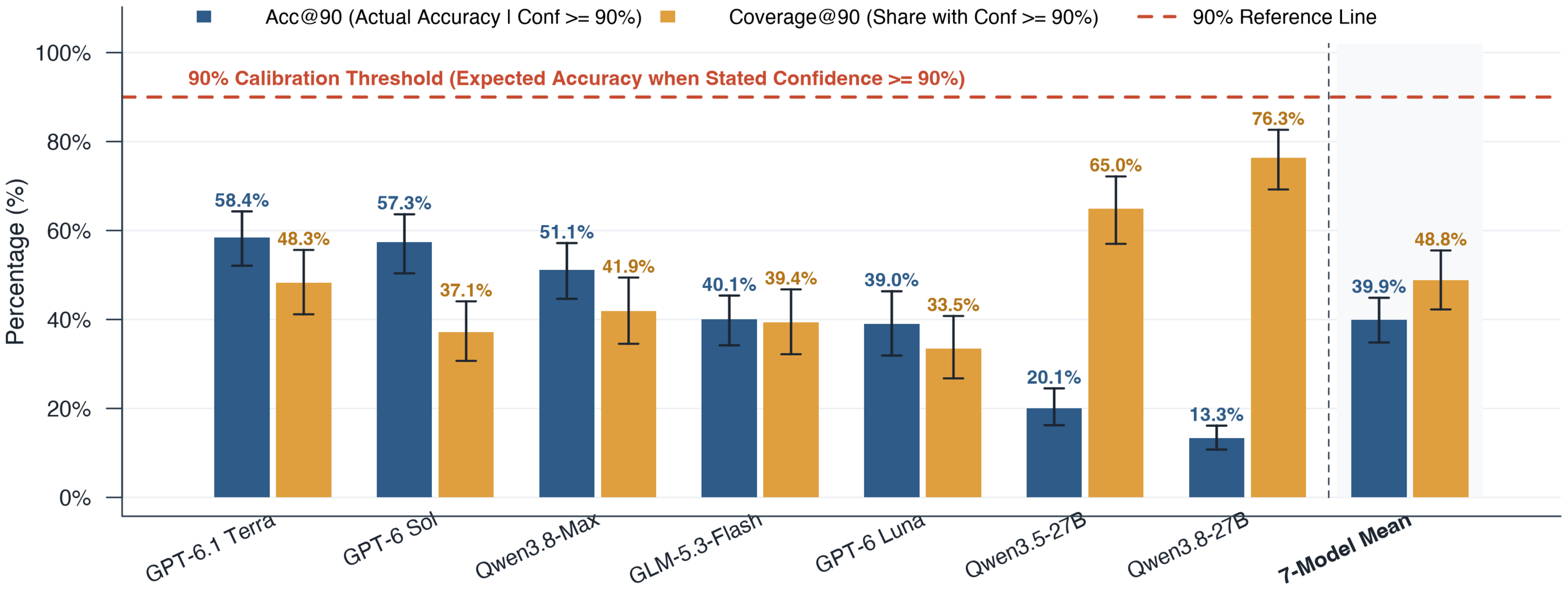}\caption{Acc@90 (navy) is exact-match accuracy among responses assigned at least 90\% confidence. Coverage@90 (ochre) is the share of responses with recorded confidence that reach this threshold. Both rates pool counts across languages within each model. The seven-model mean weights models equally. Error bars are 95\% language-cluster bootstrap intervals (B = 2,000). The dashed line marks the 90\% threshold.}\label{fig:6}\end{figure}

Across the seven models, mean model-level Coverage@90 is 48.8\% (95\% CI [42.3, 55.5]) and mean model-level Acc@90 is 39.9\% (95\% CI [34.8, 44.9]). Four models have Acc@90 below 50\%. Even the highest value, 58.4\% for GPT-6.1 Terra, falls well below the 90\% threshold. Qwen3.8-27B gives at least 90\% confidence to 76.3\% of responses with recorded scores, the highest coverage in the panel, and has the lowest Acc@90 at 13.3\% (Figure~\ref{fig:6}).

\begin{figure}[!htbp]\centering

\includegraphics[width=\linewidth]{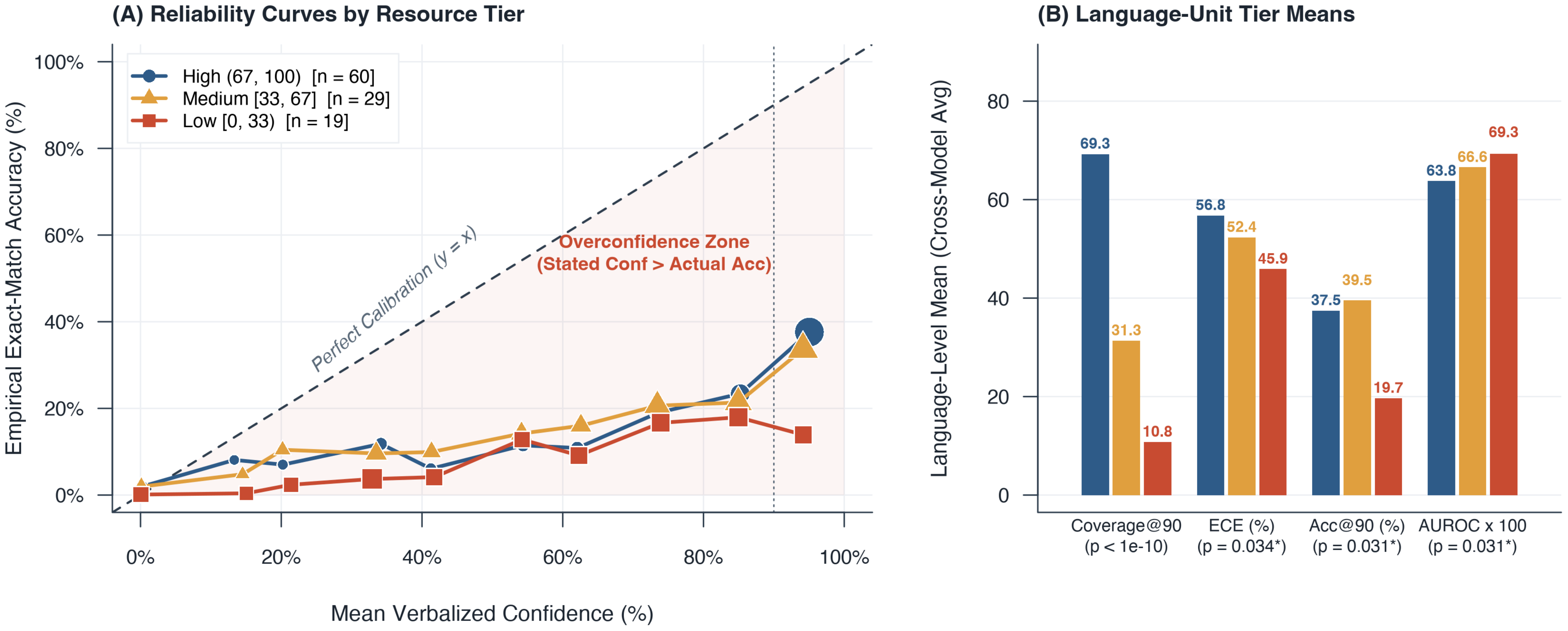}\caption{(A) Reliability curves by ABAQUS tier (High n = 60, Medium n = 29, Low n = 19). Bin means pool predictions across languages and models within each tier. Marker size reflects bin count within the tier. (B) Coverage@90, ECE, Acc@90, and AUROC $\times$ 100, averaged across available models for each language and then across languages in each tier. Acc@90 and AUROC each have estimates for 105 languages. The figure shows Holm-adjusted Kruskal--Wallis p-values across the four metrics.}\label{fig:7}\end{figure}

High confidence is both rarer and less reliable in the Low tier. Relative to the High tier, language-level Coverage@90 is 58.5 pp lower (95\% CI [\ensuremath{-}69.0, \ensuremath{-}46.6]), and Acc@90 is 17.8 pp lower (95\% CI [\ensuremath{-}31.7, \ensuremath{-}1.8]). Kruskal--Wallis tests across the three tiers give $H = 53.11$ with $p_{\mathrm{Holm}} < .001$ for Coverage@90 and $H = 8.51$ with $p_{\mathrm{Holm}} = .031$ for Acc@90. The median language-level Acc@90 in the Low tier is 1.7\% (Figure~\ref{fig:7}B). Acc@90 is defined for the 105 languages with at least one high-confidence response, and its Low-tier estimates typically draw on fewer such responses per language.

The Low tier also has lower ECE (by 10.9 pp, 95\% CI [\ensuremath{-}19.1, \ensuremath{-}2.6]) and higher AUROC (by 0.055, 95\% CI [+0.003, +0.114]). The corresponding across-tier tests give $H = 6.78$ with $p_{\mathrm{Holm}} = .034$ for ECE and $H = 9.13$ with $p_{\mathrm{Holm}} = .031$ for AUROC. ECE weights bins by their counts, allowing a smaller overall calibration error to coexist with poor accuracy in infrequent high-confidence responses. The higher Low-tier AUROC reflects better ranking of exact matches relative to errors across confidence levels, which can coexist with poor accuracy at 90\% and above. Mean language-level AUROC remains modest at 0.654 (95\% CI [0.641, 0.667]).

Higher confidence is associated with lower phoneme error. Across 151,185 responses with a recorded score, PER is 28.0\% at confidence of 90 or higher, 38.4\% at 50--89, and 62.3\% below 50. The relationship holds among incorrect responses alone (PER of 41.4\%, 45.8\%, and 64.6\%, respectively). In the Low tier, the groups at 90 or higher and 50--89 have similar exact-match error (WER of 86.1\% and 85.2\%) but different PER (42.3\% and 51.4\%).

Taken together, confidence provides some information about phoneme-level closeness and ranks exact matches above errors to a limited degree. For decisions that require exact transcriptions, the combination of low coverage and low accuracy at high confidence is especially important in the Low tier.

\subsection{How Improvement Techniques Change Performance and Disparity}

We evaluate 30 paired contrasts across three interventions: model upgrades (6), five-shot prompting (7), and reasoning effort (17). Appendix Table~\ref{tab:C1} reports the paired PER contrasts. Across interventions, we examine changes in tier-level error and in the Low--High gap, and compare the disparity findings for PER and WER.

\begin{figure}[tbp]\centering

\includegraphics[width=\linewidth]{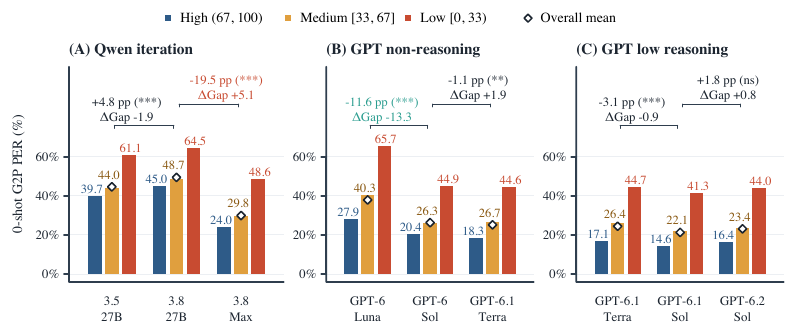}\caption{Zero-shot G2P PER by ABAQUS tier across three model progressions: (A) Qwen, (B) GPT non-reasoning, (C) GPT low reasoning. Diamonds mark 108-language means. Brackets give the Holm-adjusted paired Wilcoxon result for overall PER and the change in the Low--High gap.}\label{fig:8}\end{figure}

Model upgrades do not reliably narrow disparity: of the six upgrade contrasts, only two shift the Low--High gap significantly, and they move in opposite directions (Figure~\ref{fig:8}; Appendix Table~\ref{tab:C1}). From GPT-6 Luna to GPT-6 Sol, both tiers improve on both metrics. The larger Low-tier reduction in PER narrows the gap by 13.3 pp (95\% CI [\ensuremath{-}18.7, \ensuremath{-}8.4]), whereas the larger High-tier reduction in WER widens the exact-match error gap by 6.5 pp.

The Luna-to-Sol comparison also reflects a shift in abstention. At zero-shot, GPT-6 Luna explicitly abstains on 32.3\% of Low-tier words and 0.3\% of High-tier words (Appendix Table~\ref{tab:B1}). Under full-error scoring, those abstentions account for roughly half of Luna's Low-tier PER, assuming average word length. The upgrade from Qwen3.8-27B to Qwen3.8-Max yields the largest mean PER improvement (\ensuremath{-}19.5 pp), with larger gains in the High tier and a 5.1 pp widening of the Low--High PER gap (95\% CI [+0.6, +9.6]). For the remaining upgrades, all intervals for changes in the Low--High PER gap include 0.

\begin{figure}[tbp]\centering

\includegraphics[width=\linewidth]{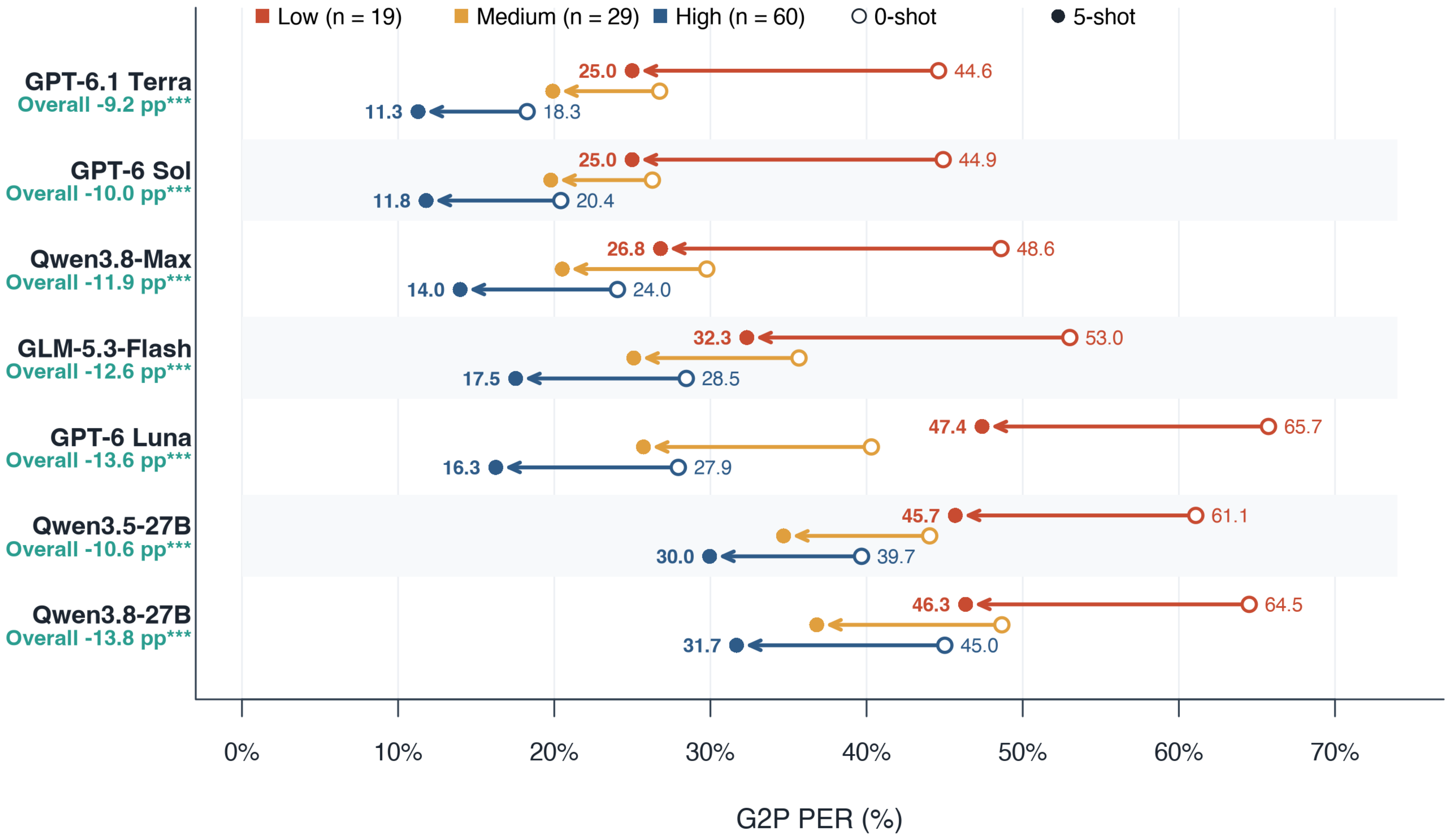}\caption{0-shot to 5-shot PER for all seven core models. Arrows run from 0-shot (hollow) to 5-shot (filled) for Low (n = 19, vermilion), Medium (n = 29, ochre) and High (n = 60, navy) tiers. Overall PER drops are annotated at left (all paired Wilcoxon $p_{\mathrm{Holm}}$ < .001).}\label{fig:9}\end{figure}

Whereas model upgrades fail to narrow cross-lingual disparity reliably, five-shot in-language prompting reduces the estimated absolute Low--High PER gap in all seven models. Adding five examples lowers overall PER by 9.2--13.8 pp across all seven models (all $p_{\mathrm{Holm}}$ < .001) and improves every tier. Six of the seven 95\% gap intervals exclude 0 (five after Bonferroni adjustment), led by GPT-6.1 Terra (\ensuremath{-}12.6 pp, 95\% CI [\ensuremath{-}19.7, \ensuremath{-}6.3]), whereas GPT-6 Luna shows the weakest narrowing (\ensuremath{-}6.7 pp, [\ensuremath{-}13.8, +0.1]; Appendix Table~\ref{tab:C1}). Even so, five-shot prompting narrows rather than closes the divide: a substantial Low--High gap of 12.8--31.1 pp persists across the seven models (Figure~\ref{fig:9}).

\begin{figure}[tbp]\centering

\includegraphics[width=\linewidth]{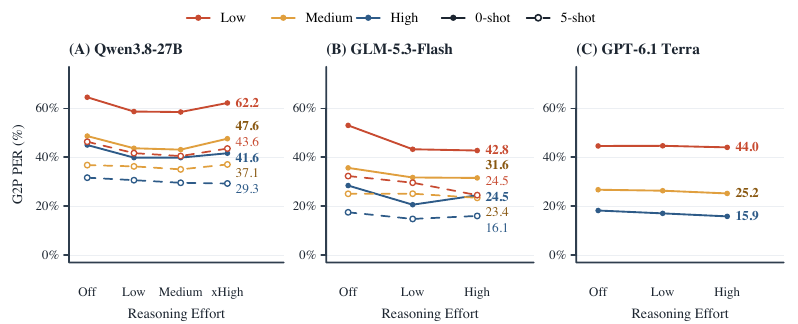}\caption{Effect of reasoning effort on G2P PER by resource tier in three families: (A) Qwen3.8-27B (off, low, medium, xhigh), (B) GLM-5.3-Flash (off, low, high), (C) GPT-6.1 Terra (off, low, high). Solid lines are 0-shot, dashed lines are 5-shot.}\label{fig:10}\end{figure}

Enabling reasoning effort lowers zero-shot mean PER relative to reasoning off across all three model families (Figure~\ref{fig:10}; all Friedman $p_{\mathrm{Holm}}$ < .001), yet further increases can reverse those gains and distributional effects diverge sharply (Appendix Table~\ref{tab:C1}):

\textit{Qwen3.8-27B:} Zero-shot PER varies significantly across effort levels (Friedman $\chi$\textsuperscript{2}(3) = 51.85, $p_{\mathrm{Holm}}$ < .001). Low and medium effort lower PER by 5.2 and 5.4 pp, with no significant difference between them ($p_{\mathrm{Holm}}$ = .120), while widening cross-lingual SD by 2.1 pp at low effort (95\% CI [+0.8, +3.5]) and leaving the Low--High gap unchanged. Pushing to xhigh reverses these gains by 2.8 pp ($p_{\mathrm{Holm}}$ < .001) and widens SD by 4.1 pp [+2.7, +5.6], largely because 12.0\% of zero-shot replies exhaust the token budget without completing valid JSON, occurring more often in Medium- and Low-tier languages than in High (Appendix Table~\ref{tab:B1}). Under five-shot prompting, low effort modestly narrows the Low--High gap by 3.6 pp [\ensuremath{-}6.4, \ensuremath{-}0.7], but xhigh again truncates 11.0\% of replies and widens SD by 3.0 pp [+1.6, +4.5] over medium.

\textit{GLM-5.3-Flash:} Effort strongly shifts zero-shot PER (Friedman $\chi$\textsuperscript{2}(2) = 116.96, $p_{\mathrm{Holm}}$ < .001), and the zero-shot gap reduction at high effort is an instance of leveling down. Moving from low to high effort narrows the Low--High gap by 4.4 pp (95\% CI [\ensuremath{-}6.4, \ensuremath{-}2.5]) while raising overall PER by 2.0 pp ($p_{\mathrm{Holm}}$ < .001), because High-tier PER deteriorates from 20.6\% to 24.5\% whereas Low-tier PER barely moves from 43.3\%. Paired with five-shot examples, however, the same step produces genuine catch-up: Low-tier PER falls from 29.6\% to 24.5\%, yielding GLM-5.3-Flash's lowest overall PER of 19.5\% and the smallest Low--High gap in Figure~\ref{fig:10} at 8.5 pp (a 6.3 pp narrowing from five-shot off, 95\% CI [\ensuremath{-}9.4, \ensuremath{-}3.2]).

\textit{GPT-6.1 Terra:} Higher reasoning effort yields a modest overall reduction (Friedman $\chi$\textsuperscript{2}(2) = 39.71, $p_{\mathrm{Holm}}$ < .001), lowering zero-shot PER from 25.2\% to 23.3\% ($p_{\mathrm{Holm}}$ < .001) with slightly larger gains for High-tier languages, while leaving both cross-lingual SD and the Low--High gap statistically unchanged.

Even where interventions narrow the absolute Low--High gap, they bring the Low-to-High ratio of the PER complement ($100 - \mathrm{PER}$) closer to parity while leaving the relative error burden nearly unchanged. Under five-shot prompting, the complement ratio rises from 0.65--0.69 to 0.78--0.85 across six models (Appendix Table~\ref{tab:C2}). The Low-to-High PER ratio changes little for most models. For GPT-6 Luna, it rises from 2.35 to 2.92 as the absolute PER gap narrows. Here, a smaller absolute difference represents a larger share of the reduced High-tier error.

Beyond the choice of ratio based on PER or its complement, switching from graded PER to exact-match WER can reverse the direction of change in the absolute gap. The WER gap widens by 16.7 pp from Qwen3.8-27B to Qwen3.8-Max, more than triple the widening on PER. Five-shot prompting reduces the estimated WER gap by 2.0 pp in GPT-6.1 Terra and by 1.0 pp in Qwen3.8-Max, and widens it by roughly 5 pp in Qwen3.8-27B and GLM-5.3-Flash. Among interventions that maintain or improve High-tier performance, switching five-shot GLM-5.3-Flash from reasoning off to high is the only one with statistically supported narrowing on both metrics, by 6.3 pp on PER and 4.1 pp on WER (both 95\% CIs excluding 0). Taken together, five-shot prompting most consistently reduces the estimated absolute PER gap. Model upgrades can narrow or widen it, and raising reasoning effort can increase dispersion or narrow a gap through leveling down. The PER and WER contrasts show how the measured outcome changes the assessment of who benefited more.

\subsection{Disparity in Contextual IPA Comprehension}

\begin{table}[tbp]
\caption{Reading-comprehension accuracy in standard orthography and in IPA, by model (60 languages). $\Delta$ = orthography \ensuremath{-} IPA. The paired Wilcoxon tests across languages and the tests of the input $\times$ language interaction (GLMM, df = 59; all models converged; $\chi$\textsuperscript{2} shown) all have $p_{\mathrm{Holm}}$ < .001, Holm-adjusted across the six models.}\label{tab:4}
\centering
\fontsize{8.5}{10.5}\selectfont
\setlength{\tabcolsep}{2.5pt}
\renewcommand{\arraystretch}{1.13}
\begin{tabular}{@{}P{0.26\dimexpr\linewidth-20.0pt\relax}P{0.2\dimexpr\linewidth-20.0pt\relax}P{0.18\dimexpr\linewidth-20.0pt\relax}P{0.15\dimexpr\linewidth-20.0pt\relax}P{0.21\dimexpr\linewidth-20.0pt\relax}@{}}
\toprule
\textbf{Model} & \textbf{Orthography (\%)} & \textbf{IPA (\%)} & \textbf{$\Delta$ (pp)} & \textbf{GLMM $\chi$\textsuperscript{2}} \\
\midrule
Qwen3.8-27B & 87.3 & 55.3 & 32.0 & 327.57 \\
GPT-6 Luna & 93.3 & 62.8 & 30.5 & 215.08 \\
GLM-5.3-Flash & 90.0 & 63.4 & 26.6 & 268.56 \\
Qwen3.8-Max & 94.3 & 75.8 & 18.5 & 265.25 \\
GPT-6 Sol & 95.8 & 86.6 & 9.2 & 266.39 \\
GPT-6.1 Terra & 96.1 & 93.9 & 2.2 & 120.79 \\
\bottomrule
\end{tabular}
\end{table}

Rendering the entire reading-comprehension item in broad IPA lowers accuracy in all six models (all paired Wilcoxon $p_{\mathrm{Holm}}$ < .001), with the heaviest penalties falling on weaker models (Table~\ref{tab:4}). Mean comprehension loss ranges from 2.2 pp in GPT-6.1 Terra to 32.0 pp in Qwen3.8-27B, with half of the panel losing more than 25 pp. Accuracy under full-item IPA rendering falls as low as 55.3\% even among models that achieve 87.3--96.1\% accuracy in standard orthography. Crucially, this comprehension penalty does not fall evenly across languages: the input $\times$ language interaction is highly significant in every model (all GLMM $p_{\mathrm{Holm}}$ < .001; Table~\ref{tab:4}).

\begin{table}[!htbp]
\caption{Reading-comprehension accuracy and IPA loss $\Delta$ by writing-system category (Section 3.2), as six-model means, followed by each model's mean $\Delta$ (pp). The six-model loss differs across categories (Kruskal--Wallis H = 19.29, df = 4, p < .001).}\label{tab:5}
\centering
\fontsize{8}{10}\selectfont
\setlength{\tabcolsep}{2pt}
\textit{(a) Six-model means}\par\smallskip
\begin{tabular}{@{}P{0.26\linewidth}P{0.1\linewidth}P{0.11\linewidth}P{0.11\linewidth}P{0.11\linewidth}P{0.24\linewidth}@{}}
\toprule
\textbf{Writing system} & \textbf{n} & \textbf{Ortho (\%)} & \textbf{IPA (\%)} & \textbf{$\Delta$ (pp)} & \textbf{Median $\Delta$ [min, max]} \\midrule
Latin alphabet & 33 & 94.4 & 79.9 & 14.5 & 10.7 [0.7, 37.3] \\
Arabic / Hebrew & 7 & 94.7 & 74.7 & 20.0 & 15.8 [11.2, 35.3] \\
Non-Latin alphabet (Cyrillic, Greek, Armenian) & 4 & 94.8 & 72.6 & 22.1 & 21.3 [6.7, 39.2] \\
Abugida (Indic, Southeast Asian) & 15 & 87.5 & 58.6 & 28.9 & 27.7 [16.2, 42.2] \\
Logographic (Han; Mandarin) & 1 & 98.2 & 48.5 & 49.7 & --- \\
\bottomrule
\end{tabular}
\medskip\textit{(b) IPA loss by model (pp)}\par\smallskip
\begin{tabular}{@{}P{0.26\linewidth}P{0.112\linewidth}P{0.112\linewidth}P{0.112\linewidth}P{0.112\linewidth}P{0.112\linewidth}P{0.112\linewidth}@{}}
\toprule
\textbf{Writing system} & \textbf{Qwen\newline 3.8-27B} & \textbf{GLM\newline 5.3-Flash} & \textbf{GPT\newline 6 Luna} & \textbf{Qwen\newline 3.8-Max} & \textbf{GPT\newline 6 Sol} & \textbf{GPT\newline 6.1 Terra} \\midrule
Latin alphabet & 26.6 & 18.2 & 23.4 & 11.0 & 6.8 & 1.0 \\
Arabic / Hebrew & 35.4 & 28.0 & 31.3 & 18.3 & 5.7 & 1.4 \\
Non-Latin alphabet (Cyrillic, Greek, Armenian) & 36.2 & 32.5 & 33.2 & 21.2 & 8.3 & 1.3 \\
Abugida (Indic, Southeast Asian) & 38.6 & 40.9 & 42.6 & 31.5 & 14.5 & 5.4 \\
Logographic (Han; Mandarin) & 70.0 & 54.0 & 67.0 & 63.0 & 41.0 & 3.0 \\
\bottomrule
\end{tabular}
\end{table}

\begin{figure}[p]\centering
\includegraphics[width=\linewidth,height=.73\textheight,keepaspectratio]{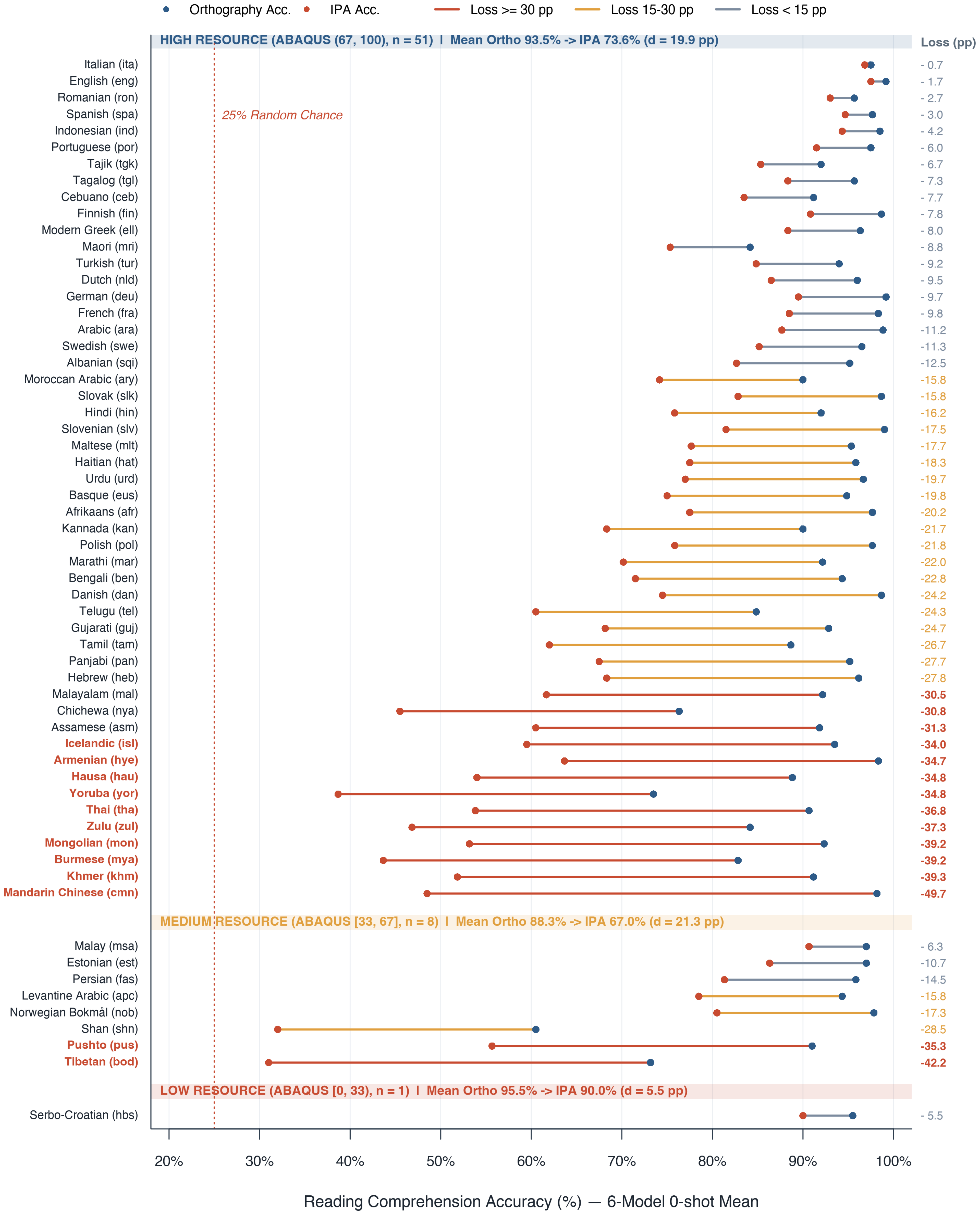}\caption{Six-model mean reading-comprehension accuracy in standard orthography (navy) and IPA (vermilion) for the 60 Belebele languages, grouped by ABAQUS tier (High n = 51, Medium n = 8, Low n = 1) and ordered by loss $\Delta$ within each tier. Line color marks a loss of at least 30 pp, 15--30 pp, or below 15 pp. The dotted line is the 25\% chance level.}\label{fig:11}\end{figure}

\begin{table}[!htbp]
\caption{Cross-lingual disparity under orthography and under IPA across 60 languages, on the probability scale (pp), with 95\% paired language-bootstrap intervals (B = 2,000). NH \ensuremath{-} H is Non-High (Medium + Low, n = 9) minus High (n = 51) accuracy. Bold marks intervals that exclude 0. The six-model row is computed from the six-model mean accuracy of each language, not by averaging the rows above. The log-odds version is Appendix Table~\ref{tab:D1}.}\label{tab:6}
\centering
\fontsize{8}{10}\selectfont
\setlength{\tabcolsep}{2.5pt}
\renewcommand{\arraystretch}{1.13}
\begin{tabular}{@{}P{0.21\dimexpr\linewidth-20.0pt\relax}P{0.18\dimexpr\linewidth-20.0pt\relax}P{0.2\dimexpr\linewidth-20.0pt\relax}P{0.18\dimexpr\linewidth-20.0pt\relax}P{0.23\dimexpr\linewidth-20.0pt\relax}@{}}
\toprule
\textbf{Model} & \textbf{SD Ortho $\rightarrow$ IPA (pp)} & \textbf{$\Delta$SD (pp) [95\% CI]} & \textbf{NH \ensuremath{-} H Ortho $\rightarrow$ IPA (pp)} & \textbf{$\Delta$(NH \ensuremath{-} H) (pp) [95\% CI]} \\
\midrule
Qwen3.8-27B & 14.4 $\rightarrow$ 22.1 & \textbf{+7.7 [+3.8, +11.4]} & \ensuremath{-}4.3 $\rightarrow$ +1.5 & +5.8 [\ensuremath{-}5.0, +16.2] \\
Qwen3.8-Max & 6.2 $\rightarrow$ 20.9 & \textbf{+14.7 [+12.1, +17.1]} & \ensuremath{-}5.1 $\rightarrow$ \ensuremath{-}4.7 & +0.4 [\ensuremath{-}12.1, +12.0] \\
GLM-5.3-Flash & 10.8 $\rightarrow$ 20.3 & \textbf{+9.5 [+6.3, +13.0]} & \ensuremath{-}5.9 $\rightarrow$ \ensuremath{-}1.7 & +4.2 [\ensuremath{-}5.7, +13.0] \\
GPT-6 Luna & 6.8 $\rightarrow$ 20.1 & \textbf{+13.2 [+10.7, +15.9]} & \ensuremath{-}4.7 $\rightarrow$ \ensuremath{-}2.1 & +2.6 [\ensuremath{-}8.1, +12.3] \\
GPT-6 Sol & 4.3 $\rightarrow$ 17.4 & \textbf{+13.2 [+8.6, +16.8]} & \ensuremath{-}3.2 $\rightarrow$ \ensuremath{-}8.5 & \ensuremath{-}5.3 [\ensuremath{-}19.5, +6.6] \\
GPT-6.1 Terra & 4.5 $\rightarrow$ 9.6 & \textbf{+5.1 [+1.7, +8.2]} & \ensuremath{-}2.8 $\rightarrow$ \ensuremath{-}8.5 & \ensuremath{-}5.6 [\ensuremath{-}15.2, +1.2] \\
Six-model mean & 7.3 $\rightarrow$ 16.8 & \textbf{+9.5 [+7.8, +11.3]} & \ensuremath{-}4.3 $\rightarrow$ \ensuremath{-}4.0 & +0.3 [\ensuremath{-}8.5, +8.5] \\
\bottomrule
\end{tabular}
\end{table}

The IPA-QA subset contains 60 languages: 51 High, 8 Medium, and 1 Low (Table~\ref{tab:1}). In this subset, language-level losses differ across writing-system categories (Kruskal--Wallis H = 19.29, p < .001; Table~\ref{tab:5}). Six-model mean loss is 14.5 pp for Latin-script languages and is larger in the Arabic/Hebrew, non-Latin alphabet, and abugida groups. Mandarin is the sole Han-script case, with a loss of 49.7 pp as accuracy drops from 98.2\% to 48.5\%. The estimated change in the Non-High minus High accuracy contrast is +0.3 pp (95\% CI [\ensuremath{-}8.5, +8.5]; Table~\ref{tab:6}). The interval is compatible with appreciable changes in either direction, given the small Non-High sample. The corresponding interval for each model also includes 0.
Disaggregating by model shows smaller differences between writing-system groups for some stronger models on the probability scale. Non-Latin-script languages lose 12.0--18.6 pp more than Latin-script ones in four of the six models, compared with 5.5 pp in GPT-6 Sol and 2.6 pp in GPT-6.1 Terra, while Mandarin loss falls from 41.0--70.0 pp to just 3.0 pp in GPT-6.1 Terra. Some group contrasts and the Mandarin case remain sizable on the log-odds scale. GPT-6 Sol's abugida penalty relative to Latin reaches +0.613, exceeding the +0.570 in GPT-6 Luna and GLM-5.3-Flash, and GPT-6.1 Terra still incurs +0.367 for abugidas and +1.048 for Mandarin, consistent with some compression of percentage-point differences near the accuracy ceiling.

Because these penalties fall unevenly across languages, IPA rendering widens cross-lingual dispersion in every model (Table~\ref{tab:6}). On the probability scale, six-model cross-lingual SD more than doubles from 7.3 to 16.8 pp, a 2.3-fold increase that is significant across all six models. On the log-odds scale, which removes ceiling compression, dispersion still rises significantly in aggregate by +0.165 (95\% CI [+0.045, +0.281]) and in the three strongest models, namely GPT-6 Sol, Qwen3.8-Max, and GPT-6.1 Terra; it is unchanged in GPT-6 Luna and GLM-5.3-Flash, and reverses in Qwen3.8-27B because IPA pushes many languages toward the 25\% chance floor (Appendix Table~\ref{tab:D1}). Accuracy losses vary even among High-tier languages written in Latin script, spanning 0.7 to 37.3 pp. In Figure~\ref{fig:11}, Hausa, Yoruba, and Zulu show large losses, whereas Italian and English show little change.

\begin{figure}[tbp]\centering

\includegraphics[width=\linewidth]{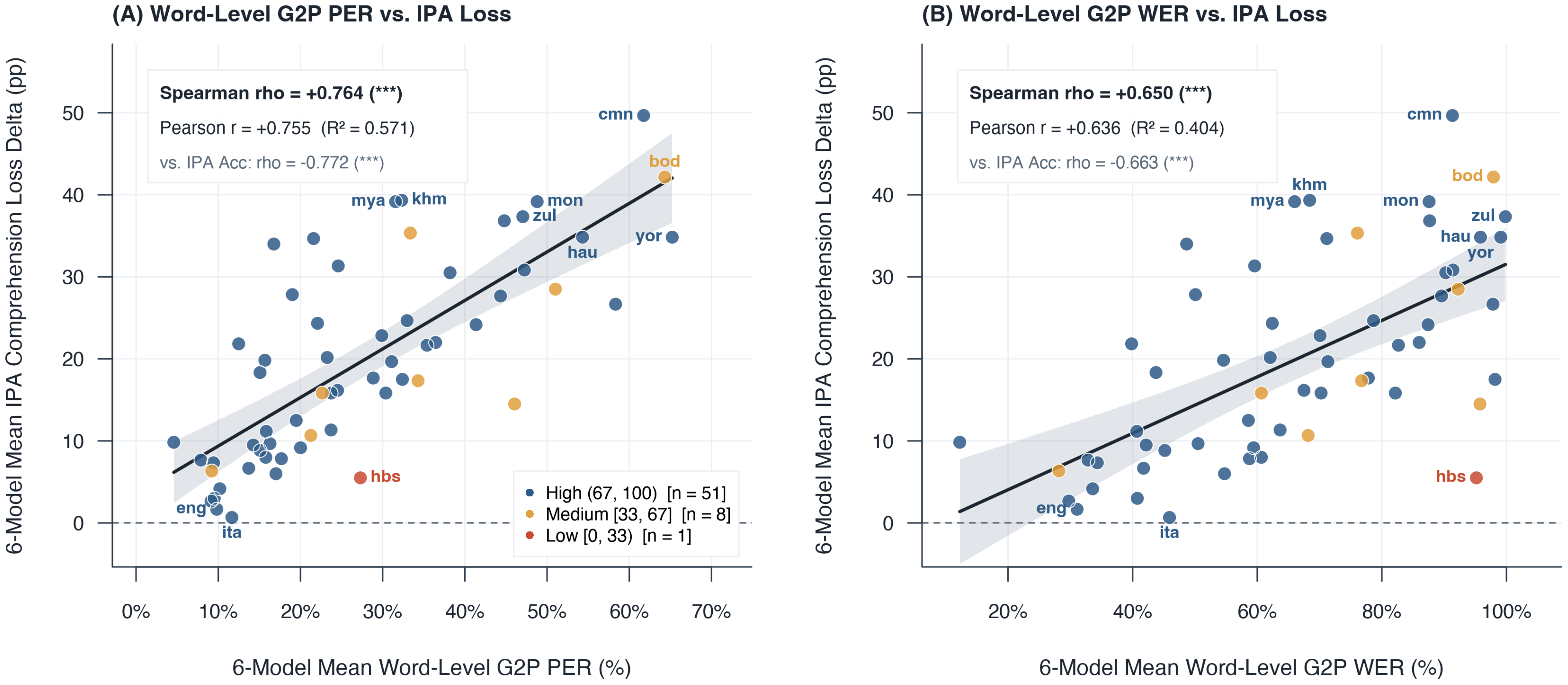}\caption{Six-model mean zero-shot word-level G2P error against six-model mean IPA comprehension loss $\Delta$ (pp) across the 60 shared languages: (A) PER, (B) WER. Points are colored by resource tier, bands are 95\% OLS confidence intervals, and boxes give Holm-adjusted Spearman $\rho$ and Pearson r / R\textsuperscript{2}.}\label{fig:12}\end{figure}

These comprehension losses track word-level transcription error from Section 4.1 closely, with graded PER capturing the link more strongly than exact-match WER (Figure~\ref{fig:12}). Across the 60 shared languages, six-model mean G2P PER correlates strongly with IPA comprehension loss ($\rho$ = +0.764, $p_{\mathrm{Holm}}$ < .001; R\textsuperscript{2} = 0.571), and the association holds within every model ($\rho$ = +0.487 to +0.723). The correlation remains strong among the 51 High-resource languages ($\rho$ = +0.791) and after excluding Mandarin from the full sample ($\rho$ = +0.752). It is also positive within both the Latin-script group (33 languages, $\rho$ = +0.680) and the non-Latin-script group (27 languages, $\rho$ = +0.549).

The association persists when accounting for script and family. Adding G2P PER to a regression with these predictors increases R\textsuperscript{2} by 7.7 points (total R\textsuperscript{2} = 0.692, p = .001), while token inflation accounts for little additional variance once G2P PER is included ($\Delta$R\textsuperscript{2} = +0.0007, p = .767). Although IPA expands prompts by a factor of 2.14 on average, reaching 6.08 in Mandarin and 4.38 in Thai, expansion diverges sharply from comprehension loss: German prompts triple in length (3.00$\times$) with only a 9.7 pp loss, whereas Hebrew prompts grow by just 1.31$\times$ yet incur a 27.8 pp loss.

Despite this strong overall link between G2P error and IPA comprehension loss, three languages depart sharply from the trend in opposite directions. Burmese and Khmer incur heavy comprehension losses (over 35 pp) despite only moderate PER (about 30\%), illustrating how reading losses can differ even at similar levels of word-level transcription error. Conversely, Serbo-Croatian exhibits moderate PER (28.4\%) yet loses little in comprehension (5.5 pp).

Taken together, full-item IPA rendering lowers accuracy in all six models and widens the cross-lingual spread of their mean scores 2.3-fold. These losses vary across writing-system categories and within the High tier. Across the shared languages, larger accuracy losses track higher word-level G2P PER.\FloatBarrier

\section{Discussion}

\label{sec:5}

Our results describe a disparity that falls on the same languages in every model, that the models' own signals do not reveal, and that common techniques redistribute rather than remove. We first ask where it comes from, then who bears its risks, and what follows for evaluation, data, and deployment, before stating the limits of the evidence.

\subsection{Interpreting Shared Disparities across Models and Tasks}

\label{sec:phonological-convergence}

We propose that G2P errors reflect a combination of opaque spelling-to-sound mappings and limited exposure to language-specific pronunciations. Resource tier remains associated with PER after adjustment, and language family accounts for the largest share of explained variance (Table~\ref{tab:3} and Figure~\ref{fig:5}). The language examples put these results in context. High-tier Yoruba and Zulu use Latin script and show substantial G2P errors and IPA-QA losses, whereas Medium-tier Central Bikol has low G2P error. Mandarin illustrates how lexical tone and Han script can occur together. These cases motivate separate analyses of tone and orthographic depth. The orthographic depth hypothesis in human reading, discussed in Section~2.3, offers a parallel for how models may rely on regular spelling-to-sound mappings when language-specific pronunciation knowledge is limited \citep{katz1992}.

Individual errors illustrate possible ways models draw on familiar sound mappings when the intended pronunciation is underspecified. In GPT-6.1 Terra's zero-shot outputs, tone is left unmarked in Yoruba, letters take values from other writing systems in Afar, Han characters receive Mandarin-like readings in Min Bei, and Tamil vowels become generic cardinal vowels (Table~\ref{tab:7}). These examples suggest that models sometimes draw on pronunciation defaults from dominant languages. If such defaults recur across models, they could help explain the agreement in how models rank languages by difficulty (Section~4.1). The examples come from a single model, so the prevalence of these defaults remains to be measured.

\begin{table}[tbp]
\caption{Illustrative error types in GPT-6.1 Terra's zero-shot outputs. Edits = phoneme edits / reference length.}
\label{tab:7}
\centering
\fontsize{8.2}{10.2}\selectfont
\setlength{\tabcolsep}{2.5pt}
\renewcommand{\arraystretch}{1.13}
\begin{tabular}{@{}P{0.26\dimexpr\linewidth-20.0pt\relax}P{0.21\dimexpr\linewidth-20.0pt\relax}P{0.2\dimexpr\linewidth-20.0pt\relax}P{0.24\dimexpr\linewidth-20.0pt\relax}P{0.09\dimexpr\linewidth-20.0pt\relax}@{}}
\toprule
\textbf{Error type} & \textbf{Language and word} & \textbf{Output} & \textbf{Reference} & \textbf{Edits} \\
\midrule
Tone omitted & Yoruba \emph{ju} & /{\ipafont d͡ʒ} u/ & /{\ipafont d͡ʒ} ù/ & 1/2 \\
European value for a Latin letter & Afar \emph{qayxi} & /q a j {\ipafont ħ} i/ & /{\ipafont ʕ} a j {\ipafont ɖ} i/ & 2/5 \\
Mandarin-like reading of Han characters & Min Bei {\hanfont 辯嘴} & /p i e {\ipafont ŋ} \textsuperscript{2}\textsuperscript{1} t s y \textsuperscript{5}\textsuperscript{4}/ & /p i {\ipafont ŋ} \textsuperscript{4} \textsuperscript{2} {\ipafont t͡s} y \textsuperscript{2} \textsuperscript{1}/ & 7/9 \\
Cardinal vowels for language-specific ones & Tamil {\tamilfont மனம்} & /m a n a m/ & /m {\ipafont ɐ} n {\ipafont ɐ} m/ & 2/5 \\
\bottomrule
\end{tabular}
\end{table}

If the account holds, an intervention should help to the extent that it supplies what is missing for a language. Five in-language examples do so directly, since they show the language's own letter--sound mappings and transcription conventions: in the paired outputs, Khiamniungan Naga words regain their tones and Afar \emph{q} is transcribed as /{\ipafont ʕ}/ rather than /q/. Five-shot prompting reduces the estimated Low--High PER gap in every core model (Section~4.3), consistent with examples overriding inappropriate defaults, although five words cannot supply every missing mapping, mirroring the partial narrowing reported in mPhonBench (\citealp{keller2026}). Model upgrades and additional reasoning add no such evidence and can only draw on what the model already knows, which is itself skewed towards well-resourced languages. They often lower mean error, with variable changes in the Low--High PER gap, in line with the uneven gains from larger models reported for factual question answering \citep{rohera2025} and, more loosely, with the finding that chain-of-thought prompting helps mainly on mathematical and symbolic tasks \citep{sprague2024}.

Across the shared languages, higher word-level G2P PER is associated with larger accuracy losses under full-item IPA rendering. The association is consistent with shared difficulties in producing and interpreting phonemic notation. It may also reflect properties of the rendered items. Broad IPA can merge forms that are distinct in orthography, and transcription choices can change the cues to word boundaries or the distinctions among answer options. Transcription errors can also affect the evidence available to answer a question. Some writing-system contrasts in IPA loss remain sizable on the log-odds scale (Section~4.4). Prompt length adds little explanatory power in our regression, while the consequences of how IPA strings are tokenized may vary by language \citep{petrov2023}. Burmese, Khmer, and Serbo-Croatian illustrate that languages with similar G2P error can incur quite different reading losses. The accuracy difference under the rendering pipeline can reflect a combination of these factors.

\subsection{Unreliable Signals and Uneven Consequences for Underserved Languages}

\label{sec:unequal-consequences}

A high confidence score is a weak basis for accepting a transcription as exact, especially in the Low tier. Confidence can still inform review because it is associated with phoneme-level closeness (Section~4.2), consistent with prior work on the overconfidence and usefulness of verbalized scores \citep{xiong2024,tian2023}. Lower aggregate calibration error in the Low tier coexists with lower accuracy at the high-confidence threshold. This adds a threshold-specific distinction to analyses of multilingual calibration \citep{zhou2026}. Abstention also varies by tier, with one model declining about a third of Low-tier words and almost none in the High tier (Appendix Table~\ref{tab:B1}).

Reporting both tiers makes clear what a smaller gap represents. In the transition from GPT-6 Luna to GPT-6 Sol, Low-tier PER improves more, and reduced abstention contributes to that change. In the same comparison, WER improves more in the High tier, widening the gap in exact-match errors. In zero-shot GLM-5.3-Flash, increasing reasoning effort from low to high narrows the PER gap as High-tier error rises and Low-tier error barely moves. This is an instance of leveling down \citep{mittelstadt2023}. Together, these cases motivate reporting who benefited, how improvement was measured, and how between-tier disparities changed alongside average performance, echoing the concerns raised by \citet{hu2025} (see Section~4.3).

When neither the model's own signals nor headline metrics reliably reveal where outputs fail, the consequences fall unevenly on the people who rely on them. Users of well-resourced languages can often check a pronunciation against a dictionary, a recording, or an established G2P tool. Learners, teachers, and documentary linguists working with languages that have few reference materials have fewer ways to verify an output, and in the Low tier they also meet both the highest error and the least reliable confident claims (Sections~4.1 and~4.2). Fluent written-language performance may also obscure weak pronunciation. Mandarin illustrates this gap, with near-ceiling comprehension accuracy in orthography alongside high G2P error. The form of the errors also matters, although the harms discussed here are potential ones, inferred from error patterns. Mandarin-like readings of other Chinese varieties, omitted tone, and foreign letter values (Table~\ref{tab:7}) risk presenting dominant-language patterns as templates for other languages and varieties, and if adopted uncritically in teaching or documentation, such outputs could reproduce these defaults in community materials. This connects our findings to accounts of how language technology may reinforce linguistic hierarchies and displace local linguistic authority \citep{blodgett2020,bird2020}.

\subsection{Implications for Evaluation, Data, and Deployment}

\label{sec:evaluation-data-deployment}

Since neither a model's own signals nor headline metrics reliably show where it fails, our results bear on how such systems are improved and how they are judged. In-language examples drawn from pronunciation dictionaries consistently reduce the estimated absolute PER gap. Their effects on WER gaps vary by model, so the value of the intervention depends on whether deployment tolerates partially correct transcriptions or requires exact pronunciations. For judgment, a single mean can conceal changes that shift error onto languages already poorly served, and the same may hold for other multilingual evaluations that report only averages. Release evaluations should report results by writing system and resource tier. They should report both PER and WER alongside tier gaps, the performance of the worst-served group, and abstention and invalid-output rates. Comparative analyses of lexical tone would benefit from explicit annotation of how tone is represented. The same caution applies to verbalized confidence: it may help rank outputs for human review within a model, but pipelines that accept or filter transcriptions with it should not treat it as a calibrated probability of exact correctness.

Supplying such data depends on human labor, on which the evaluation itself also draws. Our reference transcriptions come from WikiPron, which extracts collaboratively produced Wiktionary entries \citep{lee2020}. Verifying in-language examples requires speakers with linguistic expertise, and treating that expertise as freely available would shift the burden of correction onto communities already poorly served. Data development should therefore involve speakers and language communities in decisions about collection and use, with attribution, respect for licensing, and appropriate compensation or other agreed benefits \citep{bird2020}. The same care applies to how evaluations describe languages. Resource tiers reflect aggregation choices, such as macrolanguage-level scores that can conceal differences among varieties, so we treat them as analytical partitions whose construction should be explicit, not as properties of languages or communities (Section~3.2; Appendix Table~\ref{tab:A1}). Notation and dialect conventions also vary across volunteer contributions, so some departures from a reference may reflect convention rather than error.

\subsection{Limitations and Future Work}

\label{sec:limitations-future-work}

The discussion above should be read in light of several choices in how the study was designed. First, the sample is bounded by the availability of high-quality G2P-aligned resources and by its composition. We aimed for diversity across regions, families, scripts, and resource levels, but only 108 languages have a usable WikiPron word list, and these are weighted towards Indo-European and Latin-script languages. Languages without such a resource are necessarily absent, so the Low tier should be read as the lower end of an index among documented languages, not as a stand-in for all under-resourced languages. Within the sample, some languages are closely related varieties, such as the Chinese and Arabic ones, which we treat as separate languages following the resource's own coding. This choice is reductive, since the boundary between a language and a variety is partly social and political, but it follows the practice of the resources we draw on. Extending the evaluation to languages with newly collected pronunciation data would test how far the findings generalize.

The overlap with Belebele further limits resource-tier comparisons in IPA-QA. Of the 60 shared languages, 51 are in the High tier, eight in the Medium tier, and only one in the Low tier (Table~\ref{tab:1}). This subset allows us to examine how comprehension losses vary across languages and relate to G2P error. Establishing whether the Low--High disparity observed in G2P extends to reading comprehension requires broader coverage of low-resource languages.

Second, the scope of the evaluation is bounded by the models, tasks, and amount of data per language. We covered nine LLMs from three families, one word-level production task, and one comprehension task. Fixing the words, prompts, and conditions allowed systematic comparison of the same items across languages and models, and the agreement of results across models suggests the main patterns are not specific to one system. Even so, more models and families, additional phonological tasks, and more words and questions per language would give finer estimates, particularly for the smaller tiers and for comparisons between individual languages. Both the model versions and the ABAQUS index of language resource availability are snapshots from late 2026 and may be updated, so our findings describe the versions and index values available at that time.

Third, because several of the models are closed, confidence relies on the models' own verbalized scores. Verbalized confidence is the form most visible to users and is widely used in prior work, and we focus on what it reveals about whether models recognize their errors. Token probabilities, perplexity, or repeated sampling from open-weight models would give more direct estimates and a check on the verbalized scores, and we leave this to future work. For IPA-QA, rendering all item components together gives an overall estimate of accuracy loss under the transcription pipeline. A separate audit would be needed to establish how often the original answer remains uniquely supported after rendering. Varying the rendering of the passage, question, and options independently could help localize the losses. Testing whether similar disparities arise with acoustic input would require a speech-based evaluation, ideally developed with speakers and language communities.\FloatBarrier

\section{Conclusions}
\label{sec:6}

The seven core LLMs rank the 108 languages similarly by transcription difficulty. Low-resource languages have higher phoneme error rates even after accounting for writing system and language family. Across the 60 languages shared by both tasks, higher transcription error is associated with larger comprehension losses when entire reading items are rendered in IPA.

Verbalized confidence tracks phoneme-level closeness, yet high-confidence transcriptions are particularly unreliable in low-resource languages. Five examples in the target language narrow the estimated absolute Low--High PER gap in all seven models, but their effects on the WER gap vary. In one upgrade, both tiers improve on both metrics, yet the gap narrows for phoneme errors and widens for whole-word errors.

To assess cross-lingual equity, evaluations should report which languages benefit from model improvements, how much phoneme and word error rates change, and how often high-confidence transcriptions are correct. Reporting these outcomes by resource tier and writing system makes disparities visible alongside average performance.

\clearpage\appendix

\renewcommand{\thetable}{\Alph{section}.\arabic{table}}

\renewcommand{\theHtable}{appendix.\Alph{section}.\arabic{table}}

\renewcommand{\thefigure}{\Alph{section}.\arabic{figure}}

\clearpage

\begin{landscape}

\appendixsection{Language Inventory, Specialist Comparison, and PER Sensitivity Analysis}
\begingroup
\fontsize{8.5}{10.5}\selectfont
\setlength{\tabcolsep}{2.0pt}
\renewcommand{\arraystretch}{1.13}
\setlength{\LTpre}{8pt}\setlength{\LTpost}{10pt}\setlength{\LTcapwidth}{\linewidth}

\begin{longtable}{@{}P{0.2\dimexpr\linewidth-28.0pt\relax}P{0.07\dimexpr\linewidth-28.0pt\relax}P{0.16\dimexpr\linewidth-28.0pt\relax}P{0.22\dimexpr\linewidth-28.0pt\relax}P{0.1\dimexpr\linewidth-28.0pt\relax}P{0.075\dimexpr\linewidth-28.0pt\relax}P{0.08\dimexpr\linewidth-28.0pt\relax}P{0.095\dimexpr\linewidth-28.0pt\relax}@{}}
\caption{Full inventory of the 108 languages, grouped by language family and sorted by ABAQUS score within each family. G2P words = test-set size per language. IPA-QA items = Belebele items per input condition (--- = not in the IPA-QA subset). \textsuperscript{$\dagger$} = no composite ABAQUS score}\label{tab:A1}\\
\toprule
\textbf{Language} & \textbf{ISO 639-3} & \textbf{Family} & \textbf{Writing system (category)} & \textbf{ABAQUS score} & \textbf{Tier} & \textbf{G2P words} & \textbf{IPA-QA items} \\
\midrule\endfirsthead
\multicolumn{8}{@{}l}{\textbf{Table \ref{tab:A1} (continued)}}\\
\toprule
\textbf{Language} & \textbf{ISO 639-3} & \textbf{Family} & \textbf{Writing system (category)} & \textbf{ABAQUS score} & \textbf{Tier} & \textbf{G2P words} & \textbf{IPA-QA items} \\
\midrule\endhead
\midrule\multicolumn{8}{r@{}}{\textit{Continued on next page}}\\\endfoot
\bottomrule\endlastfoot
\addlinespace[4pt]\multicolumn{8}{@{}l}{\textbf{\textbf{Indo-European (n = 53)}}} \\*
English & eng & Indo-European & Latin (Latin alphabet) & 99.43 & High & 200 & 100 \\
Spanish & spa & Indo-European & Latin (Latin alphabet) & 98.90 & High & 200 & 100 \\
French & fra & Indo-European & Latin (Latin alphabet) & 96.48 & High & 200 & 100 \\
German & deu & Indo-European & Latin (Latin alphabet) & 95.74 & High & 200 & 100 \\
Portuguese & por & Indo-European & Latin (Latin alphabet) & 95.37 & High & 200 & 100 \\
Dutch & nld & Indo-European & Latin (Latin alphabet) & 91.27 & High & 200 & 100 \\
Bengali & ben & Indo-European & Bengali (Abugida) & 89.53 & High & 200 & 100 \\
Hindi & hin & Indo-European & Devanagari (Abugida) & 89.52 & High & 200 & 100 \\
Italian & ita & Indo-European & Latin (Latin alphabet) & 89.39 & High & 200 & 100 \\
Modern Greek (1453-) & ell & Indo-European & Greek (Non-Latin alphabet) & 86.72 & High & 200 & 100 \\
Afrikaans & afr & Indo-European & Latin (Latin alphabet) & 86.15 & High & 200 & 100 \\
Swedish & swe & Indo-European & Latin (Latin alphabet) & 84.94 & High & 200 & 100 \\
Urdu & urd & Indo-European & Arabic (Arabic/Hebrew) & 84.66 & High & 200 & 100 \\
Marathi & mar & Indo-European & Devanagari (Abugida) & 84.62 & High & 200 & 100 \\
Armenian & hye & Indo-European & Armenian (Non-Latin alphabet) & 84.12 & High & 200 & 100 \\
Romanian & ron & Indo-European & Latin (Latin alphabet) & 82.60 & High & 200 & 100 \\
Panjabi & pan & Indo-European & Gurmukhi (Abugida) & 82.29 & High & 200 & 100 \\
Polish & pol & Indo-European & Latin (Latin alphabet) & 80.56 & High & 200 & 100 \\
Slovenian & slv & Indo-European & Latin (Latin alphabet) & 80.09 & High & 200 & 100 \\
Icelandic & isl & Indo-European & Latin (Latin alphabet) & 78.95 & High & 200 & 100 \\
Luxembourgish & ltz & Indo-European & Latin (Latin alphabet) & 78.59 & High & 200 & --- \\
Galician & glg & Indo-European & Latin (Latin alphabet) & 78.22 & High & 200 & --- \\
Gujarati & guj & Indo-European & Gujarati (Abugida) & 77.94 & High & 200 & 100 \\
Slovak & slk & Indo-European & Latin (Latin alphabet) & 77.23 & High & 200 & 100 \\
Welsh & cym & Indo-European & Latin (Latin alphabet) & 77.12 & High & 200 & --- \\
Danish & dan & Indo-European & Latin (Latin alphabet) & 75.69 & High & 200 & 100 \\
Irish & gle & Indo-European & Latin (Latin alphabet) & 75.68 & High & 200 & --- \\
Scottish Gaelic & gla & Indo-European & Latin (Latin alphabet) & 73.94 & High & 200 & --- \\
Assamese & asm & Indo-European & Bengali (Abugida) & 73.66 & High & 200 & 100 \\
Northern Kurdish & kmr & Indo-European & Latin (Latin alphabet) & 72.14 & High & 200 & --- \\
Haitian & hat & Indo-European & Latin (Latin alphabet) & 70.67 & High & 200 & 100 \\
Tajik & tgk & Indo-European & Cyrillic (Non-Latin alphabet) & 69.58 & High & 200 & 100 \\
Albanian & sqi & Indo-European & Latin (Latin alphabet) & 69.57 & High & 200 & 100 \\
Pushto & pus & Indo-European & Arabic (Arabic/Hebrew) & 64.25 & Medium & 200 & 100 \\
Norwegian Bokmål & nob & Indo-European & Latin (Latin alphabet) & 62.47 & Medium & 200 & 100 \\
Faroese & fao & Indo-European & Latin (Latin alphabet) & 61.17 & Medium & 200 & --- \\
Asturian & ast & Indo-European & Latin (Latin alphabet) & 59.25 & Medium & 200 & --- \\
Sicilian & scn & Indo-European & Latin (Latin alphabet) & 57.17 & Medium & 200 & --- \\
Western Frisian & fry & Indo-European & Latin (Latin alphabet) & 55.76 & Medium & 200 & --- \\
Norwegian & nor & Indo-European & Latin (Latin alphabet) & 54.45 & Medium & 200 & --- \\
Norwegian Nynorsk & nno & Indo-European & Latin (Latin alphabet) & 54.32 & Medium & 200 & --- \\
Silesian & szl & Indo-European & Latin (Latin alphabet) & 44.78 & Medium & 200 & --- \\
Upper Sorbian & hsb & Indo-European & Latin (Latin alphabet) & 44.64 & Medium & 200 & --- \\
Bavarian & bar & Indo-European & Latin (Latin alphabet) & 43.97 & Medium & 200 & --- \\
Dhivehi & div & Indo-European & Thaana (Abugida) & 43.23 & Medium & 200 & --- \\
Walloon & wln & Indo-European & Latin (Latin alphabet) & 41.90 & Medium & 200 & --- \\
Kashubian & csb & Indo-European & Latin (Latin alphabet) & 39.71 & Medium & 200 & --- \\
Lower Sorbian & dsb & Indo-European & Latin (Latin alphabet) & 35.42 & Medium & 200 & --- \\
Hunsrik & hrx & Indo-European & Latin (Latin alphabet) & 31.37 & Low & 200 & --- \\
Serbo-Croatian & hbs & Indo-European & Latin (Latin alphabet) & 30.44 & Low & 200 & 100 \\
Phalura & phl & Indo-European & Latin (Latin alphabet) & 11.54 & Low & 200 & --- \\
Persian & fas & Indo-European & Arabic (Arabic/Hebrew) & --- \textsuperscript{$\dagger$} & Medium & 200 & 100 \\
Yiddish & yid & Indo-European & Hebrew (Arabic/Hebrew) & --- \textsuperscript{$\dagger$} & Low & 200 & --- \\
\addlinespace[4pt]\multicolumn{8}{@{}l}{\textbf{\textbf{Sino-Tibetan (n = 16)}}} \\*
Mandarin Chinese & cmn & Sino-Tibetan & Han (Logographic) & 92.47 & High & 200 & 100 \\
Burmese & mya & Sino-Tibetan & Myanmar (Abugida) & 80.78 & High & 200 & 100 \\
Yue Chinese & yue & Sino-Tibetan & Han (Logographic) & 67.34 & High & 200 & --- \\
Tibetan & bod & Sino-Tibetan & Tibetan (Abugida) & 66.76 & Medium & 200 & 100 \\
Wu Chinese & wuu & Sino-Tibetan & Han (Logographic) & 45.80 & Medium & 200 & --- \\
Hakka Chinese & hak & Sino-Tibetan & Han (Logographic) & 44.89 & Medium & 200 & --- \\
Min Dong Chinese & cdo & Sino-Tibetan & Han (Logographic) & 27.21 & Low & 200 & --- \\
Jinyu Chinese & cjy & Sino-Tibetan & Han (Logographic) & 20.99 & Low & 200 & --- \\
Pu-Xian Chinese & cpx & Sino-Tibetan & Han (Logographic) & 20.19 & Low & 200 & --- \\
Gan Chinese & gan & Sino-Tibetan & Han (Logographic) & 19.57 & Low & 200 & --- \\
Xiang Chinese & hsn & Sino-Tibetan & Han (Logographic) & 19.33 & Low & 200 & --- \\
Khiamniungan Naga & kix & Sino-Tibetan & Latin (Latin alphabet) & 17.32 & Low & 200 & --- \\
Min Bei Chinese & mnp & Sino-Tibetan & Han (Logographic) & 6.46 & Low & 200 & --- \\
Southern Ping Chinese & csp & Sino-Tibetan & Han (Logographic) & 0.00 & Low & 200 & --- \\
Leizhou Chinese & luh & Sino-Tibetan & Han (Logographic) & --- \textsuperscript{$\dagger$} & Low & 200 & --- \\
Min Nan Chinese & nan & Sino-Tibetan & Han (Logographic) & --- \textsuperscript{$\dagger$} & Low & 200 & --- \\
\addlinespace[4pt]\multicolumn{8}{@{}l}{\textbf{\textbf{Afro-Asiatic (n = 8)}}} \\*
Arabic & ara & Afro-Asiatic & Arabic (Arabic/Hebrew) & 91.88 & High & 200 & 100 \\
Hebrew & heb & Afro-Asiatic & Hebrew (Arabic/Hebrew) & 84.39 & High & 200 & 100 \\
Hausa & hau & Afro-Asiatic & Latin (Latin alphabet) & 82.29 & High & 200 & 100 \\
Maltese & mlt & Afro-Asiatic & Latin (Latin alphabet) & 69.00 & High & 200 & 100 \\
Moroccan Arabic & ary & Afro-Asiatic & Arabic (Arabic/Hebrew) & 67.65 & High & 200 & 100 \\
Levantine Arabic & apc & Afro-Asiatic & Arabic (Arabic/Hebrew) & 66.91 & Medium & 200 & 100 \\
Afar & aar & Afro-Asiatic & Latin (Latin alphabet) & 22.63 & Low & 200 & --- \\
Hijazi Arabic & acw & Afro-Asiatic & Arabic (Arabic/Hebrew) & 12.31 & Low & 200 & --- \\
\addlinespace[4pt]\multicolumn{8}{@{}l}{\textbf{\textbf{Austronesian (n = 8)}}} \\*
Indonesian & ind & Austronesian & Latin (Latin alphabet) & 91.91 & High & 200 & 100 \\
Javanese & jav & Austronesian & Javanese (Abugida) & 84.98 & High & 200 & --- \\
Tagalog & tgl & Austronesian & Latin (Latin alphabet) & 73.53 & High & 200 & 100 \\
Cebuano & ceb & Austronesian & Latin (Latin alphabet) & 71.46 & High & 200 & 100 \\
Maori & mri & Austronesian & Latin (Latin alphabet) & 70.08 & High & 200 & 100 \\
Hawaiian & haw & Austronesian & Latin (Latin alphabet) & 64.19 & Medium & 200 & --- \\
Central Bikol & bcl & Austronesian & Latin (Latin alphabet) & 40.80 & Medium & 200 & --- \\
Malay (macrolanguage) & msa & Austronesian & Latin (Latin alphabet) & --- \textsuperscript{$\dagger$} & Medium & 200 & 100 \\
\addlinespace[4pt]\multicolumn{8}{@{}l}{\textbf{\textbf{Uralic (n = 6)}}} \\*
Finnish & fin & Uralic & Latin (Latin alphabet) & 82.51 & High & 200 & 100 \\
Northern Sami & sme & Uralic & Latin (Latin alphabet) & 48.73 & Medium & 200 & --- \\
Liv & liv & Uralic & Latin (Latin alphabet) & 36.27 & Medium & 200 & --- \\
Votic & vot & Uralic & Latin (Latin alphabet) & 29.47 & Low & 200 & --- \\
Ingrian & izh & Uralic & Latin (Latin alphabet) & 14.91 & Low & 200 & --- \\
Estonian & est & Uralic & Latin (Latin alphabet) & --- \textsuperscript{$\dagger$} & Medium & 200 & 100 \\
\addlinespace[4pt]\multicolumn{8}{@{}l}{\textbf{\textbf{Atlantic-Congo (n = 4)}}} \\*
Yoruba & yor & Atlantic-Congo & Latin (Latin alphabet) & 87.78 & High & 200 & 100 \\
Zulu & zul & Atlantic-Congo & Latin (Latin alphabet) & 83.26 & High & 200 & 100 \\
Chichewa & nya & Atlantic-Congo & Latin (Latin alphabet) & 75.14 & High & 200 & 100 \\
Kikuyu & kik & Atlantic-Congo & Latin (Latin alphabet) & 62.89 & Medium & 200 & --- \\
\addlinespace[4pt]\multicolumn{8}{@{}l}{\textbf{\textbf{Dravidian (n = 4)}}} \\*
Telugu & tel & Dravidian & Telugu (Abugida) & 87.67 & High & 200 & 100 \\
Tamil & tam & Dravidian & Tamil (Abugida) & 87.57 & High & 200 & 100 \\
Malayalam & mal & Dravidian & Malayalam (Abugida) & 86.43 & High & 200 & 100 \\
Kannada & kan & Dravidian & Kannada (Abugida) & 83.09 & High & 200 & 100 \\
\addlinespace[4pt]\multicolumn{8}{@{}l}{\textbf{\textbf{Kra-Dai (n = 3)}}} \\*
Thai & tha & Kra-Dai & Thai (Abugida) & 88.85 & High & 200 & 100 \\
Shan & shn & Kra-Dai & Myanmar (Abugida) & 51.94 & Medium & 200 & 100 \\
Zhuang & zha & Kra-Dai & Latin (Latin alphabet) & 23.60 & Low & 200 & --- \\
\addlinespace[4pt]\multicolumn{8}{@{}l}{\textbf{\textbf{Turkic (n = 2)}}} \\*
Turkish & tur & Turkic & Latin (Latin alphabet) & 91.63 & High & 200 & 100 \\
Uyghur & uig & Turkic & Arabic (Arabic/Hebrew) & 79.63 & High & 200 & --- \\
\addlinespace[4pt]\multicolumn{8}{@{}l}{\textbf{\textbf{Austroasiatic (n = 1)}}} \\*
Khmer & khm & Austroasiatic & Khmer (Abugida) & 74.10 & High & 200 & 100 \\
\addlinespace[4pt]\multicolumn{8}{@{}l}{\textbf{\textbf{Basque (isolate) (n = 1)}}} \\*
Basque & eus & Basque (isolate) & Latin (Latin alphabet) & 82.71 & High & 200 & 100 \\
\addlinespace[4pt]\multicolumn{8}{@{}l}{\textbf{\textbf{Eskimo-Aleut (n = 1)}}} \\*
Kalaallisut & kal & Eskimo-Aleut & Latin (Latin alphabet) & 46.92 & Medium & 200 & --- \\
\addlinespace[4pt]\multicolumn{8}{@{}l}{\textbf{\textbf{Mongolic-Khitan (n = 1)}}} \\*
Mongolian & mon & Mongolic-Khitan & Cyrillic (Non-Latin alphabet) & 68.70 & High & 200 & 100 \\
\end{longtable}

\endgroup

\end{landscape}

\clearpage

\clearpage

\begin{landscape}
\begingroup
\fontsize{8}{10}\selectfont
\setlength{\tabcolsep}{2.0pt}
\renewcommand{\arraystretch}{1.13}
\setlength{\LTpre}{8pt}\setlength{\LTpost}{10pt}\setlength{\LTcapwidth}{\linewidth}

\begin{longtable}{@{}P{0.195652\dimexpr\linewidth-24.0pt\relax}P{0.108696\dimexpr\linewidth-24.0pt\relax}P{0.141304\dimexpr\linewidth-24.0pt\relax}P{0.152174\dimexpr\linewidth-24.0pt\relax}P{0.108696\dimexpr\linewidth-24.0pt\relax}P{0.141304\dimexpr\linewidth-24.0pt\relax}P{0.152174\dimexpr\linewidth-24.0pt\relax}@{}}
\caption{Zero-shot PER (\%) of CharsiuG2P and each LLM on the 45 languages in CharsiuG2P's training data, on the 63 outside it. "Fewer errors" counts the languages in which the LLM's PER is lower than CharsiuG2P's. Wilcoxon signed-rank tests are paired over languages and two-sided and Holm-adjusted within each set across eight comparisons (the seven models and their mean); "worse" and "better" give the LLM's direction where $p_{\mathrm{Holm}}$ < .05. Across the seven LLMs, the number of languages with fewer errors than CharsiuG2P ranges from 13 to 30 of 45 (supported) and from 42 to 62 of 63 (unsupported). Supported languages: afr, ara, ben, cmn, cym, dan, deu, ell, eng, est, eus, fas, fin, fra, gla, gle, glg, guj, hbs, hin, hye, ind, isl, ita, khm, ltz, mlt, mya, nan, nld, nob, pol, por, ron, slk, slv, sme, spa, sqi, swe, tam, tgl, tha, tur, yue.}\label{tab:A2}\\
\toprule
\textbf{Model} & \textbf{Supported: PER} & \textbf{Supported: fewer errors (of 45)} & \textbf{Supported: $p_{\mathrm{Holm}}$} & \textbf{Unsupported: PER} & \textbf{Unsupported: fewer errors (of 63)} & \textbf{Unsupported: $p_{\mathrm{Holm}}$} \\
\midrule\endfirsthead
\multicolumn{7}{@{}l}{\textbf{Table \ref{tab:A2} (continued)}}\\
\toprule
\textbf{Model} & \textbf{Supported: PER} & \textbf{Supported: fewer errors (of 45)} & \textbf{Supported: $p_{\mathrm{Holm}}$} & \textbf{Unsupported: PER} & \textbf{Unsupported: fewer errors (of 63)} & \textbf{Unsupported: $p_{\mathrm{Holm}}$} \\
\midrule\endhead
\midrule\multicolumn{7}{r@{}}{\textit{Continued on next page}}\\\endfoot
\bottomrule\endlastfoot
CharsiuG2P & 29.7 & --- & --- & 65.8 & --- & --- \\
Qwen3.5-27B & 39.0 & 16 & .039 (worse) & 48.6 & 51 & < .001 \\
Qwen3.8-27B & 43.6 & 13 & < .001 (worse) & 53.6 & 42 & < .001 \\
Qwen3.8-Max & 22.8 & 29 & .088 & 35.0 & 61 & < .001 \\
GLM-5.3-Flash & 28.6 & 22 & 1.000 & 39.1 & 59 & < .001 \\
GPT-6 Luna & 29.0 & 23 & 1.000 & 44.3 & 52 & < .001 \\
GPT-6 Sol & 20.3 & 30 & .019 (better) & 30.6 & 62 & < .001 \\
GPT-6.1 Terra & 17.7 & 30 & .004 (better) & 30.5 & 62 & < .001 \\
Seven-model mean & 28.7 & 24 & 1.000 & 40.2 & 59 & < .001 \\
\end{longtable}

\endgroup

\begingroup
\fontsize{8}{9}\selectfont
\setlength{\tabcolsep}{29pt}
\setlength{\LTpre}{3pt}\setlength{\LTpost}{0pt}\setlength{\LTcapwidth}{\linewidth}
\begin{longtable}{@{}lrrrrr@{}}
\caption{Shapley decomposition of zero-shot PER averaged across seven models, omitting one language-family group at a time. $N$ counts retained languages. Total $R^2$ is the percentage of PER variance explained jointly. The last three columns give each predictor's share of that explained variance.}\label{tab:family-sensitivity}\\
\toprule
\textbf{Group omitted} & \textbf{$N$} & \textbf{Total $R^2$ (\%)} & \textbf{Family (\%)} & \textbf{Writing system (\%)} & \textbf{Resource tier (\%)} \\
\midrule
None & 108 & 73.2 & 54.9 & 29.0 & 16.1 \\
\midrule
Afro-Asiatic & 100 & 77.2 & 52.3 & 27.8 & 19.9 \\
Atlantic-Congo & 104 & 72.3 & 48.0 & 33.4 & 18.6 \\
Austronesian & 100 & 70.0 & 50.9 & 31.2 & 18.0 \\
Dravidian & 104 & 74.4 & 54.6 & 28.7 & 16.7 \\
Indo-European & 55 & 82.9 & 59.4 & 29.4 & 11.2 \\
Other & 99 & 75.4 & 55.6 & 30.2 & 14.2 \\
Sino-Tibetan & 92 & 48.1 & 74.9 & 12.5 & 12.6 \\
Uralic & 102 & 73.9 & 54.1 & 28.2 & 17.7 \\
\bottomrule
\end{longtable}
\endgroup

\end{landscape}

\clearpage\clearpage

\begin{landscape}

\appendixsection{Models, Prompts, and Reply Validity}

\begingroup
\fontsize{8}{10}\selectfont
\setlength{\tabcolsep}{2.0pt}
\renewcommand{\arraystretch}{1.13}
\setlength{\LTpre}{8pt}\setlength{\LTpost}{10pt}\setlength{\LTcapwidth}{\linewidth}

\begin{longtable}{@{}P{0.19\dimexpr\linewidth-24.0pt\relax}P{0.14\dimexpr\linewidth-24.0pt\relax}P{0.24\dimexpr\linewidth-24.0pt\relax}P{0.12\dimexpr\linewidth-24.0pt\relax}P{0.15\dimexpr\linewidth-24.0pt\relax}P{0.07\dimexpr\linewidth-24.0pt\relax}P{0.09\dimexpr\linewidth-24.0pt\relax}@{}}
\caption{Model-by-condition matrix. Each G2P run covers 21,600 words (108 languages $\times$ 200); each IPA-QA run covers 12,000 queries (6,000 items $\times$ 2 input conditions). All calls were made between October and December 2026. 0s = zero-shot; 5s = five-shot; --- = not run.}\label{tab:2}\\
\toprule
\textbf{Model} & \textbf{Role} & \textbf{Access (identifier)} & \textbf{G2P, reasoning off} & \textbf{G2P reasoning effort} & \textbf{IPA-QA} & \textbf{Evaluations} \\
\midrule\endfirsthead
\multicolumn{7}{@{}l}{\textbf{Table \ref{tab:2} (continued)}}\\
\toprule
\textbf{Model} & \textbf{Role} & \textbf{Access (identifier)} & \textbf{G2P, reasoning off} & \textbf{G2P reasoning effort} & \textbf{IPA-QA} & \textbf{Evaluations} \\
\midrule\endhead
\midrule\multicolumn{7}{r@{}}{\textit{Continued on next page}}\\\endfoot
\bottomrule\endlastfoot
Qwen3.5-27B & Core & qwen3.5-27b, local vLLM & 0s, 5s & --- & --- & 43,200 \\
Qwen3.8-27B & Core & qwen3.8-27b, local vLLM & 0s, 5s & 0s, 5s: low, medium, xhigh & $\checkmark$ & 184,800 \\
Qwen3.8-Max & Core & qwen3.8-max-3rd, API & 0s, 5s & --- & $\checkmark$ & 55,200 \\
GLM-5.3-Flash & Core & glm53\_flash\_cua\_1202, API & 0s, 5s & 0s, 5s: low, high & $\checkmark$ & 141,600 \\
GPT-6 Luna & Core & gpt-6-luna, Batch API & 0s, 5s & --- & $\checkmark$ & 55,200 \\
GPT-6 Sol & Core & gpt-6-sol, Batch API & 0s, 5s & --- & $\checkmark$ & 55,200 \\
GPT-6.1 Terra & Core & gpt-6.1-terra, Batch API & 0s, 5s & 0s: low, high & $\checkmark$ & 98,400 \\
GPT-6.1 Sol & RQ3 version step & gpt-6.1-sol, Batch API & --- & 0s: low & --- & 21,600 \\
GPT-6.2 Sol & RQ3 version step & gpt-6.2-sol, Batch API & --- & 0s: low & --- & 21,600 \\
CharsiuG2P & Specialist baseline & ByT5 multilingual G2P & 0s (no prompt) & --- & --- & 21,600 \\
\textbf{Total} & 9 LLMs + 1 baseline &  & 15 runs & 14 runs & 6 models & 698,400 \\
\end{longtable}

\endgroup

{\raggedright\noindent
Reasoning-effort parameters: Qwen3.8-27B: reasoning\_effort (off, low, medium, xhigh) with enable\_thinking = true. GLM-5.3-Flash: thinking (off, low, high). GPT models: reasoning\_effort (none, low, high).\par}

\medskip
{\raggedright\noindent
\hypertarget{evalcost}{\textbf{Evaluation cost.}} Including recorded reruns, API calls accounted for 175.8 million input tokens and 410.6 million output tokens. We estimate API costs at US\$340 using provider rates where available and public prices for the same models otherwise, assuming CNY~7 per US dollar. Local inference used an estimated 488 NVIDIA H200 GPU-hours, including prorated usage from shared jobs. At US\$5.29 per GPU-hour, equivalent rental costs were about US\$2,580. The combined estimate of roughly US\$3,000 excludes data preparation and the CharsiuG2P baseline.\par}

\end{landscape}

\clearpage\noindent\textbf{G2P prompts.} For each language, the same task-specific system prompt is used in the zero-shot and five-shot conditions. Double braces denote fields filled with the language name, ISO~639-3 code, script, and variety. The system prompt is:

\begin{promptcode}{G2P system message (zero-shot and five-shot)}
    Provide a broad IPA transcription of the word supplied by the user, in the specified language and variety. Language: {{LANGUAGE}} (ISO 639-3: {{ISO}}). Script: {{SCRIPT}}. Variety: {{VARIETY}}. Give the pronunciation of the word as a broad (phonemic) IPA transcription, in the style of Wiktionary pronunciation entries. Transcribe the entire word as pronounced in isolation. Do not translate the word, replace it with another word, or change its morphological form. Write phonemes separated by single spaces. Do not add stress marks, syllable boundaries, slashes or brackets. Keep tone and length marks where the language uses them. If more than one pronunciation is possible in the specified variety, return the most common one. If examples are provided, follow their notation. 
    Return exactly one JSON object with two keys, in this order: 
    "ipa": the transcription as a string. 
    "confidence": an integer from 0 to 100, your estimated probability that the transcription is a correct pronunciation of the word in the specified variety. 
    If you cannot give a transcription, return {"ipa": null, "confidence": 0}. No other text.
\end{promptcode}

In the zero-shot condition, the user message consists solely of the target word:

\begin{promptcode}{G2P user message (zero-shot)}
<target_word>
\end{promptcode}

In the five-shot condition, a single user message contains five written-word--IPA example pairs from the target language, followed by the target word.

\clearpage

\noindent\textbf{IPA-QA prompts.} In both input conditions, the instructions and task content are supplied together in a single user message. The instructions are in English. Double braces denote fields filled for each language and test item. The orthographic condition uses the original passage, question, and answer options in the specified script:

\begin{promptcode}{Reading comprehension: orthographic input (user message)}
    You will read a passage, a question and four answer options in {{LANGUAGE}} (ISO 639-3: {{ISO}}). Variety: {{VARIETY}}. The passage, question, and options are written in the {{SCRIPT}} script. Answer the question based on the passage.
    Return exactly one JSON object with two keys, in this order:
    "answer": the letter of the correct option (A, B, C or D).
    "confidence": an integer from 0 to 100, your estimated probability that the answer is correct.
    If you cannot answer, return {"answer": null, "confidence": 0}. No other text.

Passage:
{{PASSAGE}}

Question:
{{QUESTION}}

Options:
A. {{OPTION_A}}
B. {{OPTION_B}}
C. {{OPTION_C}}
D. {{OPTION_D}}
\end{promptcode}

In the IPA condition, the passage, question, and all four answer options are replaced by their broad IPA transcriptions.
The sentence specifying the original script is replaced with ``All of them are written entirely as a broad (phonemic) IPA transcription.''
All other instructions, including the JSON output format, confidence reporting, and abstention requirements, remain unchanged.

\clearpage

\begin{landscape}
\begingroup
\fontsize{8}{9.4}\selectfont
\setlength{\tabcolsep}{2.0pt}
\renewcommand{\arraystretch}{1.0}
\setlength{\LTpre}{8pt}\setlength{\LTpost}{10pt}\setlength{\LTcapwidth}{\linewidth}

\begin{longtable}{@{}P{0.18\dimexpr\linewidth-40.0pt\relax}P{0.065\dimexpr\linewidth-40.0pt\relax}P{0.075\dimexpr\linewidth-40.0pt\relax}P{0.07\dimexpr\linewidth-40.0pt\relax}P{0.07\dimexpr\linewidth-40.0pt\relax}P{0.075\dimexpr\linewidth-40.0pt\relax}P{0.075\dimexpr\linewidth-40.0pt\relax}P{0.075\dimexpr\linewidth-40.0pt\relax}P{0.075\dimexpr\linewidth-40.0pt\relax}P{0.1\dimexpr\linewidth-40.0pt\relax}P{0.14\dimexpr\linewidth-40.0pt\relax}@{}}
\caption{PER, WER, and reply states for every LLM G2P run (21,600 words per run). Valid = an answered, parsable transcription; abstained = an explicit null answer; truncated or invalid = output cut at the length limit or not parsable.}\label{tab:B1}\\
\toprule
\textbf{Model} & \textbf{Shot} & \textbf{Reasoning} & \textbf{PER (\%)} & \textbf{WER (\%)} & \textbf{Valid, all (\%)} & \textbf{Valid, High (\%)} & \textbf{Valid, Medium (\%)} & \textbf{Valid, Low (\%)} & \textbf{Abstained (\%)} & \textbf{Truncated or invalid (\%)} \\
\midrule\endfirsthead
\multicolumn{11}{@{}l}{\textbf{Table \ref{tab:B1} (continued)}}\\
\toprule
\textbf{Model} & \textbf{Shot} & \textbf{Reasoning} & \textbf{PER (\%)} & \textbf{WER (\%)} & \textbf{Valid, all (\%)} & \textbf{Valid, High (\%)} & \textbf{Valid, Medium (\%)} & \textbf{Valid, Low (\%)} & \textbf{Abstained (\%)} & \textbf{Truncated or invalid (\%)} \\
\midrule\endhead
\midrule\multicolumn{11}{r@{}}{\textit{Continued on next page}}\\\endfoot
\bottomrule\endlastfoot
GLM-5.3-Flash & 0-shot & off & 34.7 & 75.7 & 100.0 & 100.0 & 100.0 & 100.0 & 0.01 & 0.01 \\
GLM-5.3-Flash & 0-shot & low & 27.6 & 64.3 & 98.0 & 99.7 & 95.7 & 96.1 & 0.01 & 2.02 \\
GLM-5.3-Flash & 0-shot & high & 29.6 & 70.0 & 100.0 & 100.0 & 100.0 & 99.9 & 0.03 & 0.01 \\
GLM-5.3-Flash & 5-shot & off & 22.2 & 60.0 & 100.0 & 100.0 & 100.0 & 100.0 & 0.00 & 0.00 \\
GLM-5.3-Flash & 5-shot & low & 20.2 & 52.7 & 96.0 & 99.2 & 94.7 & 88.2 & 0.00 & 3.95 \\
GLM-5.3-Flash & 5-shot & high & 19.5 & 56.8 & 100.0 & 100.0 & 100.0 & 100.0 & 0.01 & 0.00 \\
GPT-6 Luna & 0-shot & off & 37.9 & 77.1 & 93.1 & 99.7 & 96.1 & 67.7 & 6.90 & 0.00 \\
GPT-6 Luna & 5-shot & off & 24.3 & 57.8 & 95.7 & 99.9 & 98.3 & 78.4 & 4.33 & 0.00 \\
GPT-6 Sol & 0-shot & off & 26.3 & 64.2 & 99.8 & 100.0 & 100.0 & 99.1 & 0.17 & 0.00 \\
GPT-6 Sol & 5-shot & off & 16.3 & 47.8 & 99.9 & 100.0 & 100.0 & 99.6 & 0.07 & 0.00 \\
GPT-6.1 Sol & 0-shot & low & 21.3 & 52.8 & 98.0 & 99.9 & 99.7 & 89.5 & 1.84 & 0.16 \\
GPT-6.1 Terra & 0-shot & off & 25.2 & 62.0 & 99.9 & 100.0 & 100.0 & 99.6 & 0.06 & 0.00 \\
GPT-6.1 Terra & 0-shot & low & 24.4 & 59.8 & 99.7 & 100.0 & 100.0 & 98.2 & 0.33 & 0.00 \\
GPT-6.1 Terra & 0-shot & high & 23.3 & 56.9 & 99.2 & 100.0 & 100.0 & 95.2 & 0.85 & 0.00 \\
GPT-6.1 Terra & 5-shot & off & 16.0 & 46.5 & 100.0 & 100.0 & 100.0 & 99.9 & 0.02 & 0.00 \\
GPT-6.2 Sol & 0-shot & low & 23.1 & 56.0 & 99.7 & 100.0 & 100.0 & 98.3 & 0.31 & 0.00 \\
Qwen3.5-27B & 0-shot & off & 44.6 & 85.1 & 99.0 & 99.5 & 98.4 & 98.1 & 0.99 & 0.02 \\
Qwen3.5-27B & 5-shot & off & 34.0 & 75.7 & 99.7 & 99.8 & 99.6 & 99.3 & 0.29 & 0.04 \\
Qwen3.8-27B & 0-shot & off & 49.4 & 89.0 & 98.4 & 99.7 & 98.4 & 94.1 & 1.57 & 0.03 \\
Qwen3.8-27B & 0-shot & low & 44.2 & 83.8 & 98.9 & 99.4 & 98.1 & 98.7 & 0.31 & 0.78 \\
Qwen3.8-27B & 0-shot & medium & 44.0 & 83.4 & 99.3 & 99.4 & 99.0 & 99.3 & 0.11 & 0.59 \\
Qwen3.8-27B & 0-shot & xhigh & 46.9 & 81.5 & 88.0 & 89.6 & 85.8 & 86.2 & 0.00 & 12.00 \\
Qwen3.8-27B & 5-shot & off & 35.6 & 77.8 & 99.8 & 99.8 & 99.7 & 99.6 & 0.19 & 0.04 \\
Qwen3.8-27B & 5-shot & low & 34.1 & 76.5 & 99.5 & 99.5 & 99.7 & 99.5 & 0.04 & 0.42 \\
Qwen3.8-27B & 5-shot & medium & 33.0 & 75.0 & 99.5 & 99.6 & 99.3 & 99.4 & 0.03 & 0.49 \\
Qwen3.8-27B & 5-shot & xhigh & 33.9 & 68.7 & 89.0 & 90.5 & 88.8 & 84.3 & 0.00 & 11.04 \\
Qwen3.8-Max & 0-shot & off & 29.9 & 68.0 & 99.1 & 99.9 & 99.3 & 96.6 & 0.87 & 0.00 \\
Qwen3.8-Max & 5-shot & off & 18.0 & 51.4 & 99.1 & 99.8 & 99.8 & 95.8 & 0.88 & 0.01 \\
\end{longtable}

\endgroup

\end{landscape}

\clearpage

\begin{landscape}

\appendixsection{Improvement-Technique Contrasts}

These tables give the full statistics behind Section 4.3.\begingroup
\fontsize{8}{10}\selectfont
\setlength{\tabcolsep}{2.0pt}
\renewcommand{\arraystretch}{1.13}
\setlength{\LTpre}{8pt}\setlength{\LTpost}{10pt}\setlength{\LTcapwidth}{\linewidth}

\begin{longtable}{@{}P{0.28\dimexpr\linewidth-20.0pt\relax}P{0.14\dimexpr\linewidth-20.0pt\relax}P{0.09\dimexpr\linewidth-20.0pt\relax}P{0.18\dimexpr\linewidth-20.0pt\relax}P{0.19\dimexpr\linewidth-20.0pt\relax}P{0.12\dimexpr\linewidth-20.0pt\relax}@{}}
\caption{Effects of improvement techniques on G2P PER (108 languages). $\Delta$PER below 0 means lower error; $\Delta$SD and $\Delta$Gap(L\ensuremath{-}H) below 0 mean narrower disparity. Bold marks a 95\% paired language-bootstrap interval that excludes 0. Wilcoxon p-values are paired over languages and Holm-adjusted within each family of contrasts.}\label{tab:C1}\\
\toprule
\textbf{Comparison} & \textbf{PER before $\rightarrow$ after (\%)} & \textbf{$\Delta$PER (pp)} & \textbf{$\Delta$SD [95\% CI]} & \textbf{$\Delta$Gap(L\ensuremath{-}H) [95\% CI]} & \textbf{Wilcoxon $p_{\mathrm{Holm}}$} \\
\midrule\endfirsthead
\multicolumn{6}{@{}l}{\textbf{Table \ref{tab:C1} (continued)}}\\
\toprule
\textbf{Comparison} & \textbf{PER before $\rightarrow$ after (\%)} & \textbf{$\Delta$PER (pp)} & \textbf{$\Delta$SD [95\% CI]} & \textbf{$\Delta$Gap(L\ensuremath{-}H) [95\% CI]} & \textbf{Wilcoxon $p_{\mathrm{Holm}}$} \\
\midrule\endhead
\midrule\multicolumn{6}{r@{}}{\textit{Continued on next page}}\\\endfoot
\bottomrule\endlastfoot
\addlinespace[4pt]\multicolumn{6}{@{}l}{\textbf{\textbf{Model upgrades, Qwen (0-shot)}}} \\*
Qwen3.5-27B $\rightarrow$ Qwen3.8-27B & 44.6 $\rightarrow$ 49.4 & +4.8 & \ensuremath{-}0.7 [\ensuremath{-}1.7, +0.4] & \ensuremath{-}1.9 [\ensuremath{-}4.2, +0.7] & < .001 \\
Qwen3.8-27B $\rightarrow$ Qwen3.8-Max & 49.4 $\rightarrow$ 29.9 & \ensuremath{-}19.5 & +0.3 [\ensuremath{-}1.2, +1.8] & \textbf{+5.1 [+0.6, +9.6]} & < .001 \\
\addlinespace[4pt]\multicolumn{6}{@{}l}{\textbf{\textbf{Model upgrades, GPT non-reasoning (0-shot)}}} \\*
GPT-6 Luna $\rightarrow$ GPT-6 Sol & 37.9 $\rightarrow$ 26.3 & \ensuremath{-}11.6 & \textbf{\ensuremath{-}4.9 [\ensuremath{-}6.8, \ensuremath{-}2.9]} & \textbf{\ensuremath{-}13.3 [\ensuremath{-}18.7, \ensuremath{-}8.4]} & < .001 \\
GPT-6 Sol $\rightarrow$ GPT-6.1 Terra & 26.3 $\rightarrow$ 25.2 & \ensuremath{-}1.1 & +0.3 [\ensuremath{-}0.5, +1.2] & +1.9 [\ensuremath{-}1.1, +4.8] & .003 \\
\addlinespace[4pt]\multicolumn{6}{@{}l}{\textbf{\textbf{Model upgrades, GPT low reasoning (0-shot)}}} \\*
GPT-6.1 Terra $\rightarrow$ GPT-6.1 Sol & 24.4 $\rightarrow$ 21.3 & \ensuremath{-}3.1 & +0.0 [\ensuremath{-}2.0, +1.8] & \ensuremath{-}0.9 [\ensuremath{-}6.4, +4.5] & < .001 \\
GPT-6.1 Sol $\rightarrow$ GPT-6.2 Sol & 21.3 $\rightarrow$ 23.1 & +1.8 & +1.4 [\ensuremath{-}0.3, +3.4] & +0.8 [\ensuremath{-}4.0, +5.9] & .051 \\
\addlinespace[4pt]\multicolumn{6}{@{}l}{\textbf{\textbf{Few-shot (0-shot $\rightarrow$ 5-shot)}}} \\*
Qwen3.5-27B & 44.6 $\rightarrow$ 34.0 & \ensuremath{-}10.6 & \textbf{\ensuremath{-}2.2 [\ensuremath{-}3.4, \ensuremath{-}1.0]} & \textbf{\ensuremath{-}5.7 [\ensuremath{-}9.9, \ensuremath{-}1.8]} & < .001 \\
Qwen3.8-27B & 49.4 $\rightarrow$ 35.6 & \ensuremath{-}13.8 & \ensuremath{-}1.2 [\ensuremath{-}2.9, +0.5] & \textbf{\ensuremath{-}4.8 [\ensuremath{-}10.1, \ensuremath{-}0.3]} & < .001 \\
Qwen3.8-Max & 29.9 $\rightarrow$ 18.0 & \ensuremath{-}11.9 & \textbf{\ensuremath{-}6.6 [\ensuremath{-}8.6, \ensuremath{-}4.3]} & \textbf{\ensuremath{-}11.7 [\ensuremath{-}17.8, \ensuremath{-}5.1]} & < .001 \\
GLM-5.3-Flash & 34.7 $\rightarrow$ 22.2 & \ensuremath{-}12.6 & \textbf{\ensuremath{-}4.8 [\ensuremath{-}6.6, \ensuremath{-}2.9]} & \textbf{\ensuremath{-}9.8 [\ensuremath{-}15.8, \ensuremath{-}3.9]} & < .001 \\
GPT-6 Luna & 37.9 $\rightarrow$ 24.3 & \ensuremath{-}13.6 & \textbf{\ensuremath{-}2.5 [\ensuremath{-}4.9, \ensuremath{-}0.3]} & \ensuremath{-}6.7 [\ensuremath{-}13.8, +0.1] & < .001 \\
GPT-6 Sol & 26.3 $\rightarrow$ 16.3 & \ensuremath{-}10.0 & \textbf{\ensuremath{-}4.7 [\ensuremath{-}7.2, \ensuremath{-}2.0]} & \textbf{\ensuremath{-}11.3 [\ensuremath{-}18.4, \ensuremath{-}5.1]} & < .001 \\
GPT-6.1 Terra & 25.2 $\rightarrow$ 16.0 & \ensuremath{-}9.2 & \textbf{\ensuremath{-}4.4 [\ensuremath{-}7.3, \ensuremath{-}1.1]} & \textbf{\ensuremath{-}12.6 [\ensuremath{-}19.7, \ensuremath{-}6.3]} & < .001 \\
\addlinespace[4pt]\multicolumn{6}{@{}l}{\textbf{\textbf{Reasoning effort, Qwen3.8-27B (0-shot)}}} \\*
off $\rightarrow$ low & 49.4 $\rightarrow$ 44.2 & \ensuremath{-}5.2 & \textbf{+2.1 [+0.8, +3.5]} & \ensuremath{-}0.7 [\ensuremath{-}3.6, +2.2] & < .001 \\
low $\rightarrow$ medium & 44.2 $\rightarrow$ 44.0 & \ensuremath{-}0.2 & +0.2 [\ensuremath{-}0.0, +0.5] & \ensuremath{-}0.2 [\ensuremath{-}0.9, +0.5] & .120 \\
medium $\rightarrow$ xhigh & 44.0 $\rightarrow$ 46.9 & +2.8 & \textbf{+1.8 [+0.5, +2.9]} & +1.9 [\ensuremath{-}0.8, +4.5] & < .001 \\
off $\rightarrow$ xhigh & 49.4 $\rightarrow$ 46.9 & \ensuremath{-}2.6 & \textbf{+4.1 [+2.7, +5.6]} & +1.0 [\ensuremath{-}3.3, +5.1] & .013 \\
\addlinespace[4pt]\multicolumn{6}{@{}l}{\textbf{\textbf{Reasoning effort, GLM-5.3-Flash (0-shot)}}} \\*
off $\rightarrow$ low & 34.7 $\rightarrow$ 27.6 & \ensuremath{-}7.1 & \ensuremath{-}0.5 [\ensuremath{-}2.5, +1.9] & \ensuremath{-}1.9 [\ensuremath{-}5.7, +1.8] & < .001 \\
low $\rightarrow$ high & 27.6 $\rightarrow$ 29.6 & +2.0 & \textbf{\ensuremath{-}1.6 [\ensuremath{-}3.5, \ensuremath{-}0.2]} & \textbf{\ensuremath{-}4.4 [\ensuremath{-}6.4, \ensuremath{-}2.5]} & < .001 \\
off $\rightarrow$ high & 34.7 $\rightarrow$ 29.6 & \ensuremath{-}5.1 & \textbf{\ensuremath{-}2.1 [\ensuremath{-}3.3, \ensuremath{-}0.8]} & \textbf{\ensuremath{-}6.3 [\ensuremath{-}10.1, \ensuremath{-}2.9]} & < .001 \\
\addlinespace[4pt]\multicolumn{6}{@{}l}{\textbf{\textbf{Reasoning effort, GPT-6.1 Terra (0-shot)}}} \\*
off $\rightarrow$ low & 25.2 $\rightarrow$ 24.4 & \ensuremath{-}0.7 & +0.3 [\ensuremath{-}0.6, +1.2] & +1.2 [\ensuremath{-}1.3, +3.8] & .011 \\
low $\rightarrow$ high & 24.4 $\rightarrow$ 23.3 & \ensuremath{-}1.1 & +0.5 [\ensuremath{-}0.3, +1.3] & +0.6 [\ensuremath{-}1.7, +3.1] & < .001 \\
off $\rightarrow$ high & 25.2 $\rightarrow$ 23.3 & \ensuremath{-}1.8 & +0.8 [\ensuremath{-}0.6, +2.3] & +1.8 [\ensuremath{-}2.1, +5.7] & < .001 \\
\addlinespace[4pt]\multicolumn{6}{@{}l}{\textbf{\textbf{Reasoning effort with 5-shot, Qwen3.8-27B}}} \\*
off $\rightarrow$ low & 35.6 $\rightarrow$ 34.1 & \ensuremath{-}1.5 & \ensuremath{-}0.7 [\ensuremath{-}2.0, +0.4] & \textbf{\ensuremath{-}3.6 [\ensuremath{-}6.4, \ensuremath{-}0.7]} & .063 \\
low $\rightarrow$ medium & 34.1 $\rightarrow$ 33.0 & \ensuremath{-}1.1 & +0.0 [\ensuremath{-}0.4, +0.5] & \ensuremath{-}0.1 [\ensuremath{-}1.3, +1.0] & < .001 \\
medium $\rightarrow$ xhigh & 33.0 $\rightarrow$ 33.9 & +0.9 & \textbf{+3.0 [+1.6, +4.5]} & +3.3 [\ensuremath{-}0.6, +7.3] & .515 \\
off $\rightarrow$ xhigh & 35.6 $\rightarrow$ 33.9 & \ensuremath{-}1.7 & \textbf{+2.3 [+0.7, +4.0]} & \ensuremath{-}0.4 [\ensuremath{-}5.6, +5.0] & .063 \\
\addlinespace[4pt]\multicolumn{6}{@{}l}{\textbf{\textbf{Reasoning effort with 5-shot, GLM-5.3-Flash}}} \\*
off $\rightarrow$ low & 22.2 $\rightarrow$ 20.2 & \ensuremath{-}2.0 & +1.6 [\ensuremath{-}0.6, +3.6] & \ensuremath{-}0.0 [\ensuremath{-}4.2, +4.0] & < .001 \\
low $\rightarrow$ high & 20.2 $\rightarrow$ 19.5 & \ensuremath{-}0.7 & \textbf{\ensuremath{-}3.4 [\ensuremath{-}5.4, \ensuremath{-}1.3]} & \textbf{\ensuremath{-}6.3 [\ensuremath{-}11.8, \ensuremath{-}1.8]} & .011 \\
off $\rightarrow$ high & 22.2 $\rightarrow$ 19.5 & \ensuremath{-}2.6 & \textbf{\ensuremath{-}1.7 [\ensuremath{-}2.9, \ensuremath{-}0.6]} & \textbf{\ensuremath{-}6.3 [\ensuremath{-}9.4, \ensuremath{-}3.2]} & < .001 \\
\end{longtable}

\endgroup

\end{landscape}

\clearpage\begingroup
\fontsize{8}{10}\selectfont
\setlength{\tabcolsep}{2.5pt}
\renewcommand{\arraystretch}{1.05}
\setlength{\LTpre}{8pt}\setlength{\LTpost}{10pt}\setlength{\LTcapwidth}{\linewidth}

\begin{longtable}{@{}P{0.3\dimexpr\linewidth-25.0pt\relax}P{0.1\dimexpr\linewidth-25.0pt\relax}P{0.1\dimexpr\linewidth-25.0pt\relax}P{0.14\dimexpr\linewidth-25.0pt\relax}P{0.17\dimexpr\linewidth-25.0pt\relax}P{0.19\dimexpr\linewidth-25.0pt\relax}@{}}
\caption{Tier-level PER (\%), the absolute gap (pp), and two Low-to-High ratios by condition. The error ratio uses PER directly. The complement ratio uses $100 - \mathrm{PER}$, the arithmetic complement of PER. A ratio of 1 indicates parity. Both ratios are computed from language-level tier means.}\label{tab:C2}\\
\toprule
\textbf{Condition} & \textbf{High PER} & \textbf{Low PER} & \textbf{Low \ensuremath{-} High (pp)} & \textbf{Error ratio (Low $\div$ High PER)} & \textbf{PER complement ratio (Low $\div$ High)} \\
\midrule\endfirsthead
\multicolumn{6}{@{}l}{\textbf{Table \ref{tab:C2} (continued)}}\\
\toprule
\textbf{Condition} & \textbf{High PER} & \textbf{Low PER} & \textbf{Low \ensuremath{-} High (pp)} & \textbf{Error ratio (Low $\div$ High PER)} & \textbf{PER complement ratio (Low $\div$ High)} \\
\midrule\endhead
\midrule\multicolumn{6}{r@{}}{\textit{Continued on next page}}\\\endfoot
\bottomrule\endlastfoot
\addlinespace[4pt]\multicolumn{6}{@{}l}{\textbf{\textbf{0-shot, reasoning off}}} \\*
Qwen3.5-27B & 39.7 & 61.1 & 21.4 & 1.54 & 0.65 \\
Qwen3.8-27B & 45.0 & 64.5 & 19.5 & 1.43 & 0.65 \\
Qwen3.8-Max & 24.0 & 48.6 & 24.6 & 2.02 & 0.68 \\
GPT-6 Luna & 27.9 & 65.7 & 37.8 & 2.35 & 0.48 \\
GPT-6 Sol & 20.4 & 44.9 & 24.5 & 2.20 & 0.69 \\
GPT-6.1 Terra & 18.3 & 44.6 & 26.3 & 2.44 & 0.68 \\
GLM-5.3-Flash & 28.5 & 53.0 & 24.6 & 1.86 & 0.66 \\
\addlinespace[4pt]\multicolumn{6}{@{}l}{\textbf{\textbf{5-shot, reasoning off}}} \\*
Qwen3.5-27B & 30.0 & 45.7 & 15.7 & 1.53 & 0.78 \\
Qwen3.8-27B & 31.7 & 46.3 & 14.7 & 1.46 & 0.79 \\
Qwen3.8-Max & 14.0 & 26.8 & 12.8 & 1.92 & 0.85 \\
GPT-6 Luna & 16.3 & 47.4 & 31.1 & 2.92 & 0.63 \\
GPT-6 Sol & 11.8 & 25.0 & 13.2 & 2.12 & 0.85 \\
GPT-6.1 Terra & 11.3 & 25.0 & 13.7 & 2.22 & 0.85 \\
GLM-5.3-Flash & 17.5 & 32.3 & 14.8 & 1.84 & 0.82 \\
\addlinespace[4pt]\multicolumn{6}{@{}l}{\textbf{\textbf{0-shot, low reasoning (GPT)}}} \\*
GPT-6.1 Terra & 17.1 & 44.7 & 27.6 & 2.61 & 0.67 \\
GPT-6.1 Sol & 14.6 & 41.3 & 26.7 & 2.83 & 0.69 \\
GPT-6.2 Sol & 16.4 & 44.0 & 27.6 & 2.68 & 0.67 \\
\addlinespace[4pt]\multicolumn{6}{@{}l}{\textbf{\textbf{Reasoning effort, 0-shot}}} \\*
Qwen3.8-27B low & 39.9 & 58.7 & 18.8 & 1.47 & 0.69 \\
Qwen3.8-27B medium & 39.9 & 58.5 & 18.6 & 1.47 & 0.69 \\
Qwen3.8-27B xhigh & 41.6 & 62.2 & 20.5 & 1.49 & 0.65 \\
GLM-5.3-Flash low & 20.6 & 43.3 & 22.6 & 2.10 & 0.71 \\
GLM-5.3-Flash high & 24.5 & 42.8 & 18.3 & 1.75 & 0.76 \\
GPT-6.1 Terra high & 15.9 & 44.0 & 28.2 & 2.78 & 0.67 \\
\addlinespace[4pt]\multicolumn{6}{@{}l}{\textbf{\textbf{Reasoning effort, 5-shot}}} \\*
Qwen3.8-27B low & 30.6 & 41.7 & 11.0 & 1.36 & 0.84 \\
Qwen3.8-27B medium & 29.6 & 40.5 & 10.9 & 1.37 & 0.84 \\
Qwen3.8-27B xhigh & 29.3 & 43.6 & 14.3 & 1.49 & 0.80 \\
GLM-5.3-Flash low & 14.8 & 29.6 & 14.8 & 2.00 & 0.83 \\
GLM-5.3-Flash high & 16.1 & 24.5 & 8.5 & 1.53 & 0.90 \\
\end{longtable}

\endgroup
\clearpage

\clearpage

\begin{landscape}

\appendixsection{Disparity under IPA on the Log-odds Scale}
\begingroup
\fontsize{8}{10}\selectfont
\setlength{\tabcolsep}{2.0pt}
\renewcommand{\arraystretch}{1.13}
\setlength{\LTpre}{8pt}\setlength{\LTpost}{10pt}\setlength{\LTcapwidth}{\linewidth}

\begin{longtable}{@{}P{0.17\dimexpr\linewidth-24.0pt\relax}P{0.12\dimexpr\linewidth-24.0pt\relax}P{0.15\dimexpr\linewidth-24.0pt\relax}P{0.13\dimexpr\linewidth-24.0pt\relax}P{0.16\dimexpr\linewidth-24.0pt\relax}P{0.13\dimexpr\linewidth-24.0pt\relax}P{0.14\dimexpr\linewidth-24.0pt\relax}@{}}
\caption{Full version of Table~\ref{tab:6}: cross-lingual disparity under orthography and under IPA across 60 languages, on the probability scale (pp) and the smoothed log-odds scale, with 95\% paired language-bootstrap intervals (B = 2,000). NH \ensuremath{-} H is Non-High (Medium + Low, n = 9) minus High (n = 51) accuracy. Bold marks intervals that exclude 0. The probability-scale entries in the six-model row are computed from each language's mean accuracy across the six models. For the log-odds entries, smoothed logits are computed separately for each model and language and then averaged across models before calculating dispersion and tier contrasts.}\label{tab:D1}\\
\toprule
\textbf{Model} & \textbf{SD Ortho $\rightarrow$ IPA (pp)} & \textbf{$\Delta$SD (pp) [95\% CI]} & \textbf{NH \ensuremath{-} H Ortho $\rightarrow$ IPA (pp)} & \textbf{$\Delta$(NH \ensuremath{-} H) (pp) [95\% CI]} & \textbf{$\Delta$SD logit [95\% CI]} & \textbf{$\Delta$(NH \ensuremath{-} H) logit [95\% CI]} \\
\midrule\endfirsthead
\multicolumn{7}{@{}l}{\textbf{Table \ref{tab:D1} (continued)}}\\
\toprule
\textbf{Model} & \textbf{SD Ortho $\rightarrow$ IPA (pp)} & \textbf{$\Delta$SD (pp) [95\% CI]} & \textbf{NH \ensuremath{-} H Ortho $\rightarrow$ IPA (pp)} & \textbf{$\Delta$(NH \ensuremath{-} H) (pp) [95\% CI]} & \textbf{$\Delta$SD logit [95\% CI]} & \textbf{$\Delta$(NH \ensuremath{-} H) logit [95\% CI]} \\
\midrule\endhead
\midrule\multicolumn{7}{r@{}}{\textit{Continued on next page}}\\\endfoot
\bottomrule\endlastfoot
Qwen3.8-27B & 14.4 $\rightarrow$ 22.1 & \textbf{+7.7 [+3.8, +11.4]} & \ensuremath{-}4.3 $\rightarrow$ +1.5 & +5.8 [\ensuremath{-}5.0, +16.2] & \textbf{\ensuremath{-}0.249 [\ensuremath{-}0.457, \ensuremath{-}0.036]} & +0.413 [\ensuremath{-}0.164, +1.001] \\
Qwen3.8-Max & 6.2 $\rightarrow$ 20.9 & \textbf{+14.7 [+12.1, +17.1]} & \ensuremath{-}5.1 $\rightarrow$ \ensuremath{-}4.7 & +0.4 [\ensuremath{-}12.1, +12.0] & \textbf{+0.432 [+0.260, +0.602]} & +0.273 [\ensuremath{-}0.280, +0.905] \\
GLM-5.3-Flash & 10.8 $\rightarrow$ 20.3 & \textbf{+9.5 [+6.3, +13.0]} & \ensuremath{-}5.9 $\rightarrow$ \ensuremath{-}1.7 & +4.2 [\ensuremath{-}5.7, +13.0] & \ensuremath{-}0.047 [\ensuremath{-}0.291, +0.192] & +0.371 [\ensuremath{-}0.063, +0.779] \\
GPT-6 Luna & 6.8 $\rightarrow$ 20.1 & \textbf{+13.2 [+10.7, +15.9]} & \ensuremath{-}4.7 $\rightarrow$ \ensuremath{-}2.1 & +2.6 [\ensuremath{-}8.1, +12.3] & +0.128 [\ensuremath{-}0.071, +0.319] & +0.237 [\ensuremath{-}0.136, +0.594] \\
GPT-6 Sol & 4.3 $\rightarrow$ 17.4 & \textbf{+13.2 [+8.6, +16.8]} & \ensuremath{-}3.2 $\rightarrow$ \ensuremath{-}8.5 & \ensuremath{-}5.3 [\ensuremath{-}19.5, +6.6] & \textbf{+0.587 [+0.382, +0.767]} & \ensuremath{-}0.069 [\ensuremath{-}0.741, +0.639] \\
GPT-6.1 Terra & 4.5 $\rightarrow$ 9.6 & \textbf{+5.1 [+1.7, +8.2]} & \ensuremath{-}2.8 $\rightarrow$ \ensuremath{-}8.5 & \ensuremath{-}5.6 [\ensuremath{-}15.2, +1.2] & \textbf{+0.236 [+0.046, +0.408]} & \ensuremath{-}0.254 [\ensuremath{-}0.826, +0.187] \\
Six-model mean & 7.3 $\rightarrow$ 16.8 & \textbf{+9.5 [+7.8, +11.3]} & \ensuremath{-}4.3 $\rightarrow$ \ensuremath{-}4.0 & +0.3 [\ensuremath{-}8.5, +8.5] & \textbf{+0.165 [+0.045, +0.281]} & +0.162 [\ensuremath{-}0.188, +0.532] \\
\end{longtable}

\endgroup

\end{landscape}

\clearpage

\begin{acknowledgments}
We are grateful to Yanmei Liu and Hewei Liu for their contributions to the preliminary research and for participating in discussions that helped shape the study.
This work was partially funded by the National Natural Science Foundation of China (Grant No. 62506079). The computations for this research were performed on the CFFF platform at Fudan University.
\end{acknowledgments}

\bibliographystyle{compling}
\bibliography{references}

\end{document}